\documentclass[11pt]{article}

\usepackage[preprint]{acl}
\usepackage{times}
\usepackage{latexsym}
\usepackage[T1]{fontenc}
\usepackage[utf8]{inputenc}
\usepackage{microtype}
\usepackage{inconsolata}
\usepackage{graphicx}
\usepackage{wrapfig}
\usepackage{algorithm}
\usepackage[noend]{algpseudocode}
\usepackage{amsmath}
\usepackage{amssymb}
\usepackage{pifont}
\usepackage{url}
\usepackage{array}
\usepackage{booktabs}
\usepackage{multirow}
\usepackage{tabularx}
\usepackage{xcolor}
\usepackage{tcolorbox}
\usepackage{colortbl}
\usepackage{listings}
\usepackage{cleveref}
\usepackage{enumitem}
\usepackage{relsize}
\usepackage{upquote}
\usepackage{float}

\definecolor{methodblue}{RGB}{235,245,255}
\definecolor{sectiongray}{RGB}{235,235,235}

\newcommand{\method}{CompassRAG}
\newcommand{\answertoken}{\textcolor{teal!50!white}{\texttt{<answer>}}}
\newcommand{\searchtoken}{\textcolor{blue!50!white}{\texttt{<search>}}}
\algrenewcommand\algorithmicrequire{\textbf{Input:}}
\algrenewcommand\algorithmicensure{\textbf{Output:}}
\algrenewcommand\algorithmiccomment[1]{\hfill\textcolor{blue!80!white}{\small$\triangleright$ #1}}

\title{\method{}: Navigating Multi-Turn GraphRAG with Dynamic Evidence Memory and Retrieval}

\author{
 Yucan Guo\textsuperscript{1,2,3},
 Saiping Guan\textsuperscript{1,2,3}\thanks{Corresponding authors.},
 Miao Su\textsuperscript{1,2,3},
 Long Bai\textsuperscript{1,2,3},
 Zhongni Hou\textsuperscript{4},\\
 \textbf{Yufei Zhang\textsuperscript{4}},
 \textbf{Xiaolong Jin\textsuperscript{1,2,3}$^{\dagger}$},
 \textbf{Jiafeng Guo\textsuperscript{1,2,3}},
 \textbf{Xueqi Cheng\textsuperscript{1,2,3}},
\\
    \textsuperscript{1}State Key Laboratory of AI Safety \\
    \textsuperscript{2}Institute of Computing Technology, Chinese Academy of Sciences \\
    \textsuperscript{3}School of Computer Science and Technology, University of Chinese Academy of Sciences \\
    \textsuperscript{4}Meituan\\
    \small
    \texttt{\{guoyucan23z, guansaiping, jinxiaolong\}@ict.ac.cn
    }\\
}

\begin{document}
\maketitle

\begin{abstract}
\pretolerance=-1
\hyphenpenalty=22
\exhyphenpenalty=22
Graph Retrieval-Augmented Generation (GraphRAG) facilitates multi-hop reasoning by exploiting relational structures among entities and passages. Recent advances in agentic RAG highlight the benefits of iterative retrieval and reasoning, motivating the extension of GraphRAG to multi-turn settings. However, existing multi-turn GraphRAG methods face two limitations: evidence from earlier turns is often left implicit in the reasoning context, and graph retrieval adapts weakly to evolving evidence needs across turns.
To address these limitations, we introduce CompassRAG, a multi-turn GraphRAG framework with dynamic evidence memory and retrieval.
CompassRAG maintains a Dynamic Evidence Graph (DEG) that records answer-relevant facts as source-linked triples, providing an explicit and traceable working memory across turns. 
For retrieval, it constructs a query-aware relation graph over the corpus, conditioning edge weights on the current query and leveraging the DEG to guide subsequent evidence acquisition. 
Experiments on three multi-hop question answering benchmarks demonstrate that CompassRAG consistently outperforms existing baselines. 
Further analysis shows that dynamic evidence memory compresses retrieval history without compromising reasoning, while dynamic retrieval improves evidence acquisition.
\footnote{The code is publicly available at \url{https://github.com/YucanGuo/CompassRAG}.}
\end{abstract}

\section{Introduction}

Retrieval-Augmented Generation (RAG) has become a widely adopted paradigm for grounding Large Language Models (LLMs) with external knowledge~\citep{Lewis2020retrieval,Gao2023retrieval}. 
By providing LLMs with relevant external evidence at inference time, RAG can reduce hallucinations and improve the factuality and knowledge coverage of generated responses~\citep{Huang2025survey,Augenstein2024factuality}. 
However, conventional retrieval largely treats retrieved passages as independent pieces of evidence, making it difficult to capture relational dependencies that span multiple passages. 
Graph Retrieval-Augmented Generation (GraphRAG) addresses this limitation by explicitly modeling relations among entities and passages, enabling structured retrieval and multi-hop reasoning over interconnected evidence~\citep{Edge2024local,Gutierrez2024hipporag}. 
Recent GraphRAG systems have demonstrated the effectiveness of graph-based retrieval for knowledge-intensive Question Answering (QA)~\citep{Gutierrez2025from,Wu2026memgraphrag}.

In parallel, recent advances in agentic RAG have demonstrated the benefits of iterative interaction with external knowledge~\citep{Jin2025search, Song2025r1}. Instead of relying on a single retrieval step, an agent can repeatedly reason over available evidence, identify missing information, formulate new queries, and retrieve additional knowledge. 
In the context of GraphRAG, multi-turn reasoning has recently been explored along two main directions. 
Reinforcement Learning (RL)-based approaches train LLMs to acquire multi-turn reasoning and retrieval policies, enabling autonomous query generation and graph retrieval through dedicated policy optimization~\citep{Luo2025graph,Yu2026graphrag}. 
Learning-free approaches~\citep{Gutierrez2024hipporag,Gutierrez2025from}, on the other hand, obtain multi-turn behavior without additional policy training by coupling GraphRAG methods with existing iterative reasoning frameworks~\citep{Yao2023react,Trivedi2023interleaving}.

Despite these advances, the evidence management and retrieval mechanisms underlying multi-turn GraphRAG remain comparatively underexplored.
\ding{182} Evidence discovered in earlier turns is often left implicit and unstructured in the LLM reasoning context. Although retrieved passages can be carried across turns, the intermediate facts established during reasoning are not explicitly represented, making it difficult to selectively retain useful evidence, trace conclusions back to their sources, and avoid accumulating redundant or irrelevant context. 
\ding{183} Existing graph retrieval mechanisms are not well suited to iterative evidence acquisition across turns.
While the agent may formulate different queries across turns, existing GraphRAG methods typically use propagation strengths that are largely static. Consequently, the retriever may repeatedly favor broadly relevant graph connections instead of adapting its exploration toward the evidence currently being sought.

To address these limitations, we present \textbf{\method{}}, a framework that serves as a compass for navigating multi-turn GraphRAG with dynamic evidence memory and retrieval. 
\method{} maintains a Dynamic Evidence Graph (DEG) as an explicit evidence memory that organizes answer-relevant facts as source-linked triples and incrementally consolidates them through evidence-update operations across reasoning turns.
To control context growth during multi-turn reasoning, we introduce memory folding strategies that progressively replace raw retrieval observations with compact evidence representations, reducing dependence on the full retrieval history.
\method{} further employs a query-aware graph retrieval mechanism, where edge weights are conditioned on the current query to adapt graph propagation to the evolving reasoning objective.
The retrieved candidates are further refined using the current DEG, encouraging the acquisition of complementary evidence across turns. 
Together, these components form an iterative loop in which the reasoner updates its evidence memory, formulates the next query, retrieves new evidence, and incorporates it into the DEG.
Our contributions are summarized as follows:
\begin{itemize}[leftmargin=*]
\item We introduce \method{}, a multi-turn GraphRAG framework centered on a Dynamic Evidence Graph (DEG) that explicitly maintains answer-relevant facts together with their supporting sources across reasoning turns.
\item We propose a query-aware graph retrieval mechanism that adapts graph propagation to the evolving retrieval objective through query-conditioned edge weighting, enabling more targeted evidence acquisition across turns.
\item Experiments on three standard multi-hop QA benchmarks demonstrate that \method{} consistently outperforms existing GraphRAG and multi-turn RAG methods.
\end{itemize}

\begin{figure*}[t]
    \centering
    \includegraphics[width=\textwidth]{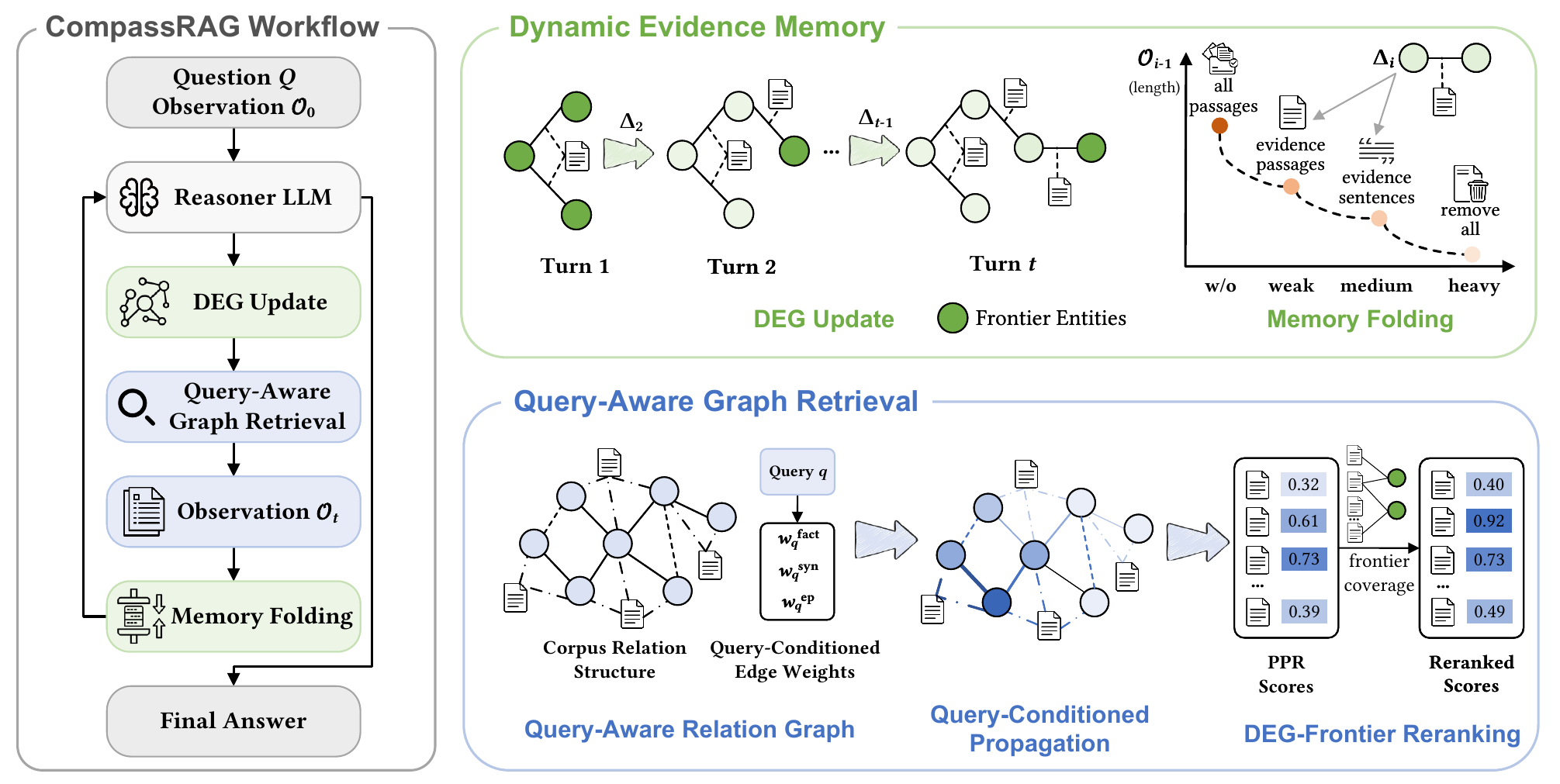}
    \caption{Overview of \method{}. The left panel illustrates the multi-turn workflow of \method{}. \textbf{Dynamic Evidence Memory} maintains source-grounded evidence across turns, while \textbf{Query-Aware Graph Retrieval} adapts graph propagation to the current query.}
    \label{fig:framework}
\end{figure*}

\section{Related Work}

\subsection{Graph Retrieval-Augmented Generation}
RAG grounds LLM generation in external evidence, but flat passage retrieval struggles to capture cross-passage dependencies. GraphRAG addresses this limitation by organizing corpus knowledge into explicit structures~\citep{Han2024retrieval,Peng2025graph,Zhang2025survey}.
Existing GraphRAG methods broadly follow two representative paradigms. 
Hierarchical methods organize corpus knowledge at multiple levels of abstraction through clustering or community detection~\citep{Sarthi2024raptor,Edge2024local,Edge2024lazygraphrag}. 
Another increasingly prominent line organizes passages and their relational facts into fine-grained graphs and uses graph algorithms for retrieval~\citep{Gutierrez2024hipporag,Guo2025lightrag,Gutierrez2025from}. HippoRAG~\citep{Gutierrez2024hipporag} first employs Personalized PageRank (PPR) to propagate relevance over an extracted relational graph for multi-hop retrieval, while HippoRAG~2~\citep{Gutierrez2025from} extends graph propagation to passage nodes. Recent work improves this PPR-based retrieval from the perspective of graph construction. LinearRAG~\citep{Zhuang2026linearrag} removes explicit relations and constructs a lightweight entity-based tri-graph, whereas MemGraphRAG~\citep{Wu2026memgraphrag} employs memory-based multi-agent graph construction to resolve conflicting facts.
QAFD-RAG~\citep{Zhou2026query} introduces query-aware flow diffusion through query--entity edge weighting.
Despite these advances, most existing methods use relations primarily for graph connectivity, ignoring their semantic relevance to the query during propagation.

\subsection{Agentic Retrieval-Augmented Generation}
Agentic RAG extends conventional retrieval into an iterative process that interleaves LLM reasoning, query formulation, and evidence retrieval~\citep{Singh2025agentic,Zhang2026landscape}.
Learning-based methods learn such interaction behaviors through RL algorithms, often using compact open-source LLMs to acquire multi-turn reasoning and retrieval policies~\citep{Jin2025search,Song2025r1}. Representative works such as Search-R1~\citep{Jin2025search} and R1-Searcher~\citep{Song2025r1} train LLMs to jointly learn reasoning and search behaviors, while Graph-R1~\citep{Luo2025graph} and GraphRAG-R1~\citep{Yu2026graphrag} extend policy optimization to GraphRAG. These methods improve agentic RAG by explicitly optimizing how LLMs reason and formulate queries, but require dedicated policy training.
In parallel, learning-free methods directly leverage the reasoning capabilities of strong LLMs and conduct agentic RAG through inference-time reasoning and retrieval interleaving, without additional policy optimization~\citep{Yao2023react,Trivedi2023interleaving,Li2025search}. Existing GraphRAG retrievers~\citep{Gutierrez2024hipporag,Gutierrez2025from,Wu2026memgraphrag} can similarly be incorporated into such iterative reasoning frameworks to perform repeated graph retrieval across turns.
However, both paradigms typically carry accumulated evidence as raw observations and reasoning text, leaving intermediate facts implicit and difficult to organize or trace to their supporting sources.

\section{\method{}}
\label{sec:method}

This section presents the technical design of \method{}. 
\S\ref{subsec:framework} provides a framework overview of the multi-turn inference loop. 
\S\ref{subsec:deg} describes dynamic evidence memory, and \S\ref{subsec:retrieval} introduces query-aware graph retrieval.

\subsection{Framework Overview}
\label{subsec:framework}
As illustrated in~\Cref{fig:framework}, \method{} couples dynamic evidence memory with query-aware graph retrieval in a multi-turn reasoning loop.
Given a question $Q$, \method{} maintains a query-specific Dynamic Evidence Graph (DEG) $\mathcal{M}_t$ that records the evidence established up to turn $t$.
Inference starts from an empty DEG, and query-aware graph retrieval first retrieves an initial observation $\mathcal{O}_0$ using the original question.
At each subsequent turn, the reasoner LLM incorporates new source-grounded facts into the DEG through evidence updates $\Delta_t$ and either produces the final answer or formulates a focused retrieval query $q_t$.
Query-aware graph retrieval then uses $q_t$ together with the current DEG $\mathcal{M}_t$ to acquire the next observation $\mathcal{O}_t$, after which previously processed retrieval context is folded according to the accumulated evidence.
This process is repeated until the answer is produced or the retrieval budget is reached.

\subsection{Dynamic Evidence Memory}
\label{subsec:deg}
To preserve established evidence without retaining the entire retrieval history, \method{} maintains a DEG as a query-specific memory that records source-grounded facts. The DEG is incrementally updated with new observations, while memory folding progressively replaces processed passage text with structured evidence retained in the DEG.

\subsubsection{DEG Update}

We represent the evidence accumulated up to turn $t$ as a query-specific DEG
\begin{equation}
    \mathcal{M}_t=(\mathcal{V}^{\mathrm{ent}}_t\cup \mathcal{V}^{\mathrm{doc}}_t,\mathcal{E}^{\mathrm{rel}}_t),
    \label{eq:deg}
\end{equation}
where $\mathcal{V}^{\mathrm{ent}}_t$ contains entity nodes, $\mathcal{V}^{\mathrm{doc}}_t$ contains source-passage pointers, and each edge $e=(s,r,o)\in\mathcal{E}^{\mathrm{rel}}_t$ represents a directed subject--relation--object fact from entity $s$ to entity $o$ with relation $r$. Each evidence edge is associated with its supporting passage $d\in\mathcal{V}^{\mathrm{doc}}_t$, explicitly recording which retrieved passage supports the fact.

At turn $t$, the reasoner LLM jointly considers the question $Q$, the current DEG $\mathcal{M}_{t-1}$, and the folded reasoning context containing the latest retrieved passages $\mathcal{O}_{t-1}$, and then produces two types of evidence updates:
\begin{equation}
    \Delta_t=\Delta_t^{\mathrm{add}}\cup\Delta_t^{\mathrm{merge}},
    \label{eq:deg-update}
\end{equation}
where
\begin{align}
\Delta_t^{\mathrm{add}}={}&\{(s,r,o,d)\mid d\in\mathcal{O}_{t-1},d\models(s,r,o), \nonumber\\
& (s,r,o)\text{ is useful for }Q\}.
\end{align}
$\Delta_t^{\mathrm{add}}$ adds source-grounded facts extracted from the latest retrieved passages, while $\Delta_t^{\mathrm{merge}}$ merges entity aliases by retaining one canonical entity and redirecting the edges of its alias to that entity. These updates are applied to $\mathcal{M}_{t-1}$ to obtain $\mathcal{M}_t$. 
Only facts grounded in the latest retrieved passages are admitted, ensuring that every retained fact remains explicitly linked to its supporting source. The DEG is then carried forward together with the reasoning history, while the amount of previously retrieved passage text retained in that history is controlled by the memory-folding mechanisms.

\subsubsection{Memory Folding}
\label{subsubsec:memory_folding}
As evidence accumulates in the DEG, retaining all previously retrieved passages becomes increasingly redundant.
We therefore use memory folding to replace processed retrieval history with compact evidence representations.
We call a retrieved passage a cited passage if it supports at least one fact added to the DEG. After processing observation $\mathcal{O}_i$, the set of cited passages is
\begin{equation}
    \mathcal{S}_i=\{d\in\mathcal{O}_i\mid \exists(s,r,o,d)\in\Delta_{i+1}\}.
    \label{eq:folding-sources}
\end{equation}
Memory folding is applied only after $\mathcal{O}_i$ has been fully processed, so newly retrieved passages are always available in full during the current reasoning turn.
To control context growth at different levels, we introduce three folding strategies, namely weak, medium, and heavy folding.

\paragraph{Weak Folding.}
Weak folding removes passages that contribute no evidence to the DEG and retains cited passages in full:
\begin{equation}
    \operatorname{Fold}_{\mathrm{weak}}(\mathcal{O}_i)=\{(d,\operatorname{Pass}(d))\mid d\in\mathcal{S}_i\}.
    \label{eq:weak-folding}
\end{equation}

\paragraph{Medium Folding.}
Medium folding further reduces each cited passage to sentences that mention entities or relations recorded in the current DEG. 
The folded observation is
\begin{equation}
    \operatorname{Fold}_{\mathrm{medium}}(\mathcal{O}_i)=\{(d,\mathcal{X}_i(d))\mid d\in\mathcal{S}_i\},
    \label{eq:medium-folding}
\end{equation}
where $\mathcal{X}_i(d)$ denotes the DEG-relevant sentences retained from cited passage $d$:
\begin{equation}
    \mathcal{X}_i(d)=\{x\in\operatorname{Sent}(d)\mid m(x,\mathcal{M}_{i+1})=1\},
    \label{eq:medium-sentences}
\end{equation}
and $m(x,\mathcal{M}_{i+1})$ indicates whether sentence $x$ mentions a DEG entity or relation. 

\paragraph{Heavy Folding.}
Heavy folding removes all previously retrieved passage text and retains only the DEG and a lightweight retrieval trace recording how many retrieved passages contribute evidence to the DEG. 

Across all three variants, only the latest DEG state is retained, progressively shifting the reasoning context from raw retrieval history toward structured evidence memory.

\subsection{Query-Aware Graph Retrieval}
\label{subsec:retrieval}

Given a retrieval query, \method{} first instantiates a query-aware relation graph with query-conditioned edge weights, and then performs PPR over the resulting graph to retrieve candidate passages, which are further refined using the current DEG through frontier-based reranking.

\subsubsection{Query-Aware Relation Graph}

Following prior GraphRAG methods~\citep{Gutierrez2024hipporag,Gutierrez2025from}, we adopt OpenIE to extract facts from corpus passages and construct a corpus relation structure $\mathcal{R}=(\mathcal{V},\mathcal{E})$ offline:
\begin{equation}
\begin{split}
    \mathcal{V}&=\mathcal{V}^{\mathrm{ent}}\cup\mathcal{V}^{\mathrm{pass}},\\
    \mathcal{E}&=\mathcal{E}^{\mathrm{fact}}\cup\mathcal{E}^{\mathrm{syn}}\cup\mathcal{E}^{\mathrm{ep}},
\end{split}
\label{eq:relation-structure}
\end{equation}
where $\mathcal{V}^{\mathrm{ent}}$ and $\mathcal{V}^{\mathrm{pass}}$ denote entity and passage nodes, respectively. Each extracted fact $f=(s,r,o)$ induces a fact edge in $\mathcal{E}^{\mathrm{fact}}$ between entities $s$ and $o$, with $f$ retained as its semantic representation. $\mathcal{E}^{\mathrm{syn}}$ connects semantically similar entities, and $\mathcal{E}^{\mathrm{ep}}$ links entities to passages they occur.

For each retrieval query $q$, \method{} instantiates a query-aware relation graph
\begin{equation}
\begin{split}
    \mathcal{G}_q&=(\mathcal{V},\mathcal{E},\mathcal{W}_q),\\
    \mathcal{W}_q&=\{w_q^{\mathrm{fact}},w_q^{\mathrm{syn}},w_q^{\mathrm{ep}}\},
\end{split}
\label{eq:relation-graph}
\end{equation}
where $\mathcal{W}_q$ assigns query-conditioned propagation strengths to the three edge types.

\subsubsection{Query-Conditioned Propagation}
We next specify edge weights in $\mathcal{W}_q$ and perform PPR over the resulting graph.
Each fact edge $f=(s,r,o)$ is weighted by the semantic relevance of the complete fact to the query:
\begin{equation}
    w^{\mathrm{fact}}_q(f)=\operatorname{sim}(q,f),
    \label{eq:fact-weight}
\end{equation}
where $\operatorname{sim}(q,x)$ denotes the nonnegative cosine similarity between the embeddings of $q$ and $x$. Conditioning on the complete fact allows both its relation semantics and entity context to influence propagation strength.

Entity--passage edges are similarly weighted by query--passage relevance:
\begin{equation}
    w^{\mathrm{ep}}_q(v,d)=\operatorname{sim}(q,d).
    \label{eq:passage-weight}
\end{equation}

To place synonym edges on the same query-dependent relevance scale as neighboring fact edges, we first compute the mean fact-edge weight incident to each entity:
\begin{equation}
\small
\mu_q(v)=
\begin{cases}
\dfrac{1}{|\mathcal{E}^{\mathrm{fact}}(v)|}\displaystyle\sum_{e\in\mathcal{E}^{\mathrm{fact}}(v)}w^{\mathrm{fact}}_q(e), & |\mathcal{E}^{\mathrm{fact}}(v)|>0\\
0, & \text{otherwise}
\end{cases},
\label{eq:local-fact-mean}
\end{equation}
where $\mathcal{E}^{\mathrm{fact}}(v)$ is the set of fact edges connected to entity $v$. A synonym edge $(u,v)$ is then assigned
\begin{equation}
    w^{\mathrm{syn}}_q(u,v)=\frac{\mu_q(u)+\mu_q(v)}{2},
    \label{eq:mean-synonym}
\end{equation}
so that its propagation strength adapts to the query-dependent relevance of its local neighborhood.

With these query-conditioned edge weights, we construct the PPR restart distribution following prior work~\citep{Gutierrez2025from} by combining fact-induced entity seeds with dense passage seeds:
\begin{equation}
    \boldsymbol{\rho}_q =
    \boldsymbol{s}^{\mathrm{ent}}_q+
    \eta\boldsymbol{s}^{\mathrm{pass}}_q,
    \label{eq:restart-distribution}
\end{equation}
where $\boldsymbol{s}^{\mathrm{ent}}_q$ assigns relevance from the top query-relevant facts to their endpoint entities, $\boldsymbol{s}^{\mathrm{pass}}_q$ contains normalized dense passage scores, and $\eta$ weights passage seeds.
The query--fact and query--passage similarities in Eqs.~\eqref{eq:fact-weight} and~\eqref{eq:passage-weight} reuse the underlying relevance scores used to construct these restart seeds, introducing no additional embedding-based similarity computation.
Query-aware PPR then computes the node relevance scores:
\begin{equation}
    \boldsymbol{p}_q=(1-\gamma)\boldsymbol{\rho}_q+\gamma\mathbf{P}_q^{\top}\boldsymbol{p}_q,
    \label{eq:query-ppr}
\end{equation}
where $\mathbf{P}_q$ is the row-normalized transition matrix induced by $\mathcal{W}_q$ and $\gamma$ is the damping factor. Thus, the current query determines not only where propagation restarts through $\boldsymbol{\rho}_q$, but also how relevance propagates across the graph through the query-conditioned transition matrix $\mathbf{P}_q$. Passage nodes are ranked by their resulting PPR relevance scores.

\begin{table*}[t]
\caption{Performance comparison between \method{} and the baselines. \textbf{Bold} denotes the best result, and \underline{underlined} values denote the second-best result. Weak, Medium, and Heavy denote the three memory-folding variants. Some baseline results are taken from the published results of HippoRAG~2~\citep{Gutierrez2025from}.}
\label{tab:main_results}
\centering
\small
\setlength{\tabcolsep}{9pt}
\resizebox{0.98\textwidth}{!}{
    \begin{tabular}{lcccccccc}
    \toprule
    \multirow{2}{*}{\textbf{Method}}
    & \multicolumn{2}{c}{\textbf{MuSiQue}}
    & \multicolumn{2}{c}{\textbf{2Wiki}}
    & \multicolumn{2}{c}{\textbf{HotpotQA}}
    & \multicolumn{2}{c}{\textbf{Average}} \\
    \cmidrule(lr){2-3}
    \cmidrule(lr){4-5}
    \cmidrule(lr){6-7}
    \cmidrule(l){8-9}
    & EM & F1 & EM & F1 & EM & F1 & EM & F1 \\
    \midrule

    \rowcolor{sectiongray}
    \multicolumn{9}{c}{\textbf{\textit{Single-Turn Methods}}} \\
    \midrule
    \multicolumn{9}{@{}l}{\textit{Non-Graph Methods}} \\
    Direct Inference 
    & 17.60 & 26.10 & 36.50 & 42.80 & 37.00 & 47.30 & 30.37 & 38.73 \\ 
    Vanilla RAG 
    & 34.70 & 45.70 & 57.50 & 61.50 & \underline{62.80} & 75.30 & 51.67 & 60.83 \\
    
    \addlinespace[1pt]
    \multicolumn{9}{@{}l}{\textit{GraphRAG Methods}} \\
    RAPTOR
    & 20.70 & 28.90 & 47.30 & 52.10 & 56.80 & 69.50 & 41.60 & 50.17 \\
    MS-GraphRAG
    & 27.30 & 38.50 & 51.40 & 58.60 & 55.20 & 68.60 & 44.63 & 55.23 \\
    HippoRAG
    & 26.20 & 35.10 & 65.00 & 71.80 & 52.60 & 63.50 & 47.93 & 56.80 \\
    HippoRAG~2
    & 37.20 & 48.60 & 65.00 & 71.00 & 62.70 & 75.50 & 54.97 & 65.03 \\
    LinearRAG
    & 30.10 & 39.79 & 59.70 & 66.27 & 53.60 & 65.95 & 47.80 & 57.34 \\
    QAFD-RAG
    & 36.80 & 48.40 & 64.80 & 71.85 & 60.40 & 73.33 & 54.00 & 64.53 \\
    MemGraphRAG
    & 40.40 & 51.22 & 64.70 & 72.19 & 61.70 & 74.14 & 55.60 & 65.85 \\

    \midrule
    \rowcolor{sectiongray}
    \multicolumn{9}{c}{\textbf{\textit{Multi-Turn Methods}}} \\
    \midrule

    \multicolumn{9}{@{}l}{\textit{RL-based Methods}} \\
    R1-Searcher
    & 29.30 & 37.60 & 41.70 & 49.00 & 46.60 & 56.70 & 39.20 & 47.77 \\
    Search-R1
    & 32.00 & 40.80 & 51.80 & 58.90 & 51.00 & 62.00 & 44.93 & 53.90 \\
    GraphRAG-R1
    & 11.42 & 20.20 & 29.61 & 38.32 & 28.40 & 39.40 & 23.14 & 32.64 \\

    \addlinespace[1pt]
    \multicolumn{9}{@{}l}{\textit{Learning-Free Methods}} \\
    HippoRAG~2 + IRCoT
    & 41.40 & 53.82 & 70.20 & 79.56 & 59.10 & 72.41 & 56.90 & 68.60 \\
    MemGraphRAG + IRCoT
    & 43.80 & 55.06 & 70.30 & 79.44 & 58.70 & 72.08 & 57.60 & 68.86 \\
    HippoRAG~2 + Search-R1
    & 34.70 & 47.22 & 71.50 & 80.04 & 56.10 & 70.01 & 54.10 & 65.76 \\
    MemGraphRAG + Search-R1
    & 34.80 & 47.62 & 71.80 & 80.25 & 56.20 & 70.03 & 54.27 & 65.97 \\

    \midrule
    \rowcolor{methodblue}
    \method{} (Weak)
    & \textbf{46.30} & 57.45 & \underline{72.90} & \underline{80.78} & 62.60 & 75.91 & 60.60 & 71.38 \\
    \rowcolor{methodblue}
    \method{} (Medium)
    & \underline{46.20} & \underline{57.58} & 72.80 & 80.54 & \textbf{63.20} & \textbf{76.56} & \underline{60.73} & \underline{71.56} \\
    \rowcolor{methodblue}
    \method{} (Heavy)
    & 45.90 & \textbf{57.72} & \textbf{73.20} & \textbf{81.32} & \textbf{63.20} & \underline{76.46} & \textbf{60.77} & \textbf{71.83} \\
    \bottomrule
    \end{tabular}
}
\end{table*}

\subsubsection{DEG-Frontier Reranking}
At turn $t$, query-aware PPR over $\mathcal{G}_{q_t}$ assigns a relevance score $p_{q_t}(d)$ to each candidate passage $d$. We then use the DEG to favor passages that extend the most recently established evidence. The frontier coverage of candidate passage $d$ is
\begin{equation}
    c_t(d)=\frac{|\mathcal{F}_t\cap\operatorname{Ent}(d)|}
    {\max(1,|\mathcal{F}_t|)},
    \label{eq:frontier-coverage}
\end{equation}
where $\mathcal{F}_t$ contains the subject and object entities from the latest non-empty DEG update, and $\operatorname{Ent}(d)$ contains the corpus entities linked to $d$. The PPR passage score is then adjusted by
\begin{equation}
\small
    \widetilde{p}_t(d)=p_{q_t}(d)\times
    \begin{cases}
        1, & d\in\mathcal{D}^{\mathrm{cited}}_t\\
        1+\lambda c_t(d), & d\notin\mathcal{D}^{\mathrm{cited}}_t
    \end{cases},
    \label{eq:deg-rerank}
\end{equation}
where $\mathcal{D}^{\mathrm{cited}}_t$ contains all source passages the DEG has already cited, and $\lambda$ controls the strength of DEG guidance. Cited passages receive no boost, while uncited passages connected to the current evidence frontier move upward in the ranking. The top $K$ passages under $\widetilde{p}_t$ form the next observation. 

Additional method and theoretical details are provided in Appendix~\ref{app:method}.

\section{Experiments}
\subsection{Experimental Setting}
\label{subsec:experimental setting}
\textbf{Evaluation Datasets.}
Following previous works~\citep{Gutierrez2024hipporag,Gutierrez2025from}, we conduct experiments on three multi-hop QA benchmarks: MuSiQue~\citep{Trivedi2022musique}, 2WikiMultiHopQA (2Wiki)~\citep{Ho2020constructing}, and HotpotQA~\citep{Yang2018hotpotqa}. 
We evaluate QA performance using Exact Match (EM) and F1, retrieval performance using Recall (R) and Complete Recall (CR), and DEG quality using accuracy- and faithfulness-based metrics.

\begin{table*}[t]
\caption{Ablation results of \method{}.}
\label{tab:ablation}
\centering
\small
\setlength{\tabcolsep}{9pt}
\resizebox{1.0\textwidth}{!}{
\begin{tabular}{lccccccccc}
\toprule
\multirow{2}{*}{\textbf{Method}}
& \multirow{2}{*}{\textbf{Folding}}
& \multicolumn{2}{c}{\textbf{MuSiQue}}
& \multicolumn{2}{c}{\textbf{2Wiki}}
& \multicolumn{2}{c}{\textbf{HotpotQA}}
& \multicolumn{2}{c}{\textbf{Average}} \\
\cmidrule(lr){3-4}
\cmidrule(lr){5-6}
\cmidrule(lr){7-8}
\cmidrule(l){9-10}
& & EM & F1 & EM & F1 & EM & F1 & EM & F1 \\

\midrule
\rowcolor{methodblue}
\method{}
& Heavy
& \underline{45.90} & \underline{57.72} & \textbf{73.20} & \textbf{81.32} & 63.20 & \underline{76.46} & \textbf{60.77} & \textbf{71.83} \\

\midrule
\rowcolor{sectiongray}
\multicolumn{10}{c}{\textbf{\textit{Evidence Memory Ablations}}} \\
\midrule
\hspace{0.4em}\textit{w/o} memory folding
& None
& \textbf{46.40} & \textbf{57.79} & 72.50 & 80.64 & 62.90 & 76.17 & \underline{60.60} & \underline{71.53} \\
\multirow{3}{*}{\hspace{0.4em}\textit{w/o} DEG-frontier reranking}
& Weak
& 45.40 & 56.50 & 72.10 & 79.90 & 62.60 & 75.83 & 60.03 & 70.74 \\
& Medium
& 45.50 & 56.52 & 72.50 & 80.43 & \underline{63.30} & \textbf{76.81} & 60.43 & 71.25 \\
& Heavy
& 45.30 & 56.84 & \underline{73.10} & \underline{81.19} & 62.80 & 76.06 & 60.40 & 71.36 \\
\hspace{0.4em}\textit{w/o} DEG
& --
& 45.00 & 57.69 & 71.60 & 80.03 & 61.70 & 74.85 & 59.43 & 70.86 \\

\midrule
\rowcolor{sectiongray}
\multicolumn{10}{c}{\textbf{\textit{Retrieval and Reasoning Ablations}}} \\
\midrule
\hspace{0.4em}\textit{w/o} multi-turn
& --
& 37.50 & 48.29 & 68.00 & 74.76 & \textbf{63.50} & 76.20 & 56.33 & 66.42 \\
\hspace{0.4em}\textit{w/o} multi-turn \& rel. weight.
& --
& 37.20 & 48.38 & 67.60 & 74.57 & 62.50 & 75.69 & 55.77 & 66.21 \\
\hspace{0.4em}\textit{w/o} multi-turn \& syn. adapt.
& --
& 37.00 & 47.85 & 66.30 & 72.98 & 63.00 & 76.13 & 55.43 & 65.65 \\

\bottomrule
\end{tabular}

}
\end{table*}

\noindent \textbf{Baselines.}
We compare against both single-turn and multi-turn methods.
For single-turn comparison, we include two non-graph baselines: Direct Inference and Vanilla RAG~\citep{Lewis2020retrieval}, and compare with representative GraphRAG methods, including RAPTOR~\citep{Sarthi2024raptor}, MS-GraphRAG~\citep{Edge2024local}, HippoRAG~\citep{Gutierrez2024hipporag}, HippoRAG~2~\citep{Gutierrez2025from}, LinearRAG~\citep{Zhuang2026linearrag}, QAFD-RAG~\citep{Zhou2026query}, and MemGraphRAG~\citep{Wu2026memgraphrag}.
For multi-turn comparison, we include the RL-based search agents R1-Searcher~\citep{Song2025r1}, Search-R1~\citep{Jin2025search}, and GraphRAG-R1~\citep{Yu2026graphrag}. 
We further evaluate graph retrievers under two representative multi-turn interaction frameworks, IRCoT~\citep{Trivedi2023interleaving} and Search-R1~\citep{Jin2025search}, by pairing each framework with HippoRAG~2 and MemGraphRAG. 
In these combinations, Search-R1 refers only to its multi-turn interaction framework rather than its released policy LLMs.

\noindent \textbf{Implementation Details.}
For \method{} and other learning-free baselines, we use Llama-3.3-70B-Instruct~\citep{Grattafiori2024llama} for OpenIE and reasoning, while RL-based baselines use their released Qwen2.5-7B~\citep{Qwen2025qwen25} policy LLMs.
Search-R1 framework combinations use Llama-3.3-70B-Instruct for consistency with the other learning-free methods.
We use NV-Embed-v2~\citep{Lee2025nvembed} as the embedding model.
All multi-turn methods are allowed up to five interaction rounds, with five passages returned per retrieval request.
Additional implementation details are provided in Appendix~\ref{app:implementation details}.

\begin{table*}[t]
\centering
\caption{Generalization of the \method{} multi-turn
framework across retrieval backbones.}
\label{tab:backbone-generalization}
\small
\setlength{\tabcolsep}{9pt}
\renewcommand{\arraystretch}{1.08}
\resizebox{\textwidth}{!}{%
\begin{tabular}{lcccccccc}
\toprule
\multirow{2}{*}{\textbf{Retrieval Backbone}}
& \multicolumn{2}{c}{\textbf{MuSiQue}}
& \multicolumn{2}{c}{\textbf{2Wiki}}
& \multicolumn{2}{c}{\textbf{HotpotQA}}
& \multicolumn{2}{c}{\textbf{Average}} \\
\cmidrule(lr){2-3}
\cmidrule(lr){4-5}
\cmidrule(lr){6-7}
\cmidrule(l){8-9}
& EM & F1 & EM & F1 & EM & F1 & EM & F1 \\
\midrule
HippoRAG~2
& 44.90 & 57.35 & \textbf{73.70} & 81.57
& 61.80 & 75.10 & 60.13 & 71.34 \\

MemGraphRAG
& 45.10 & 57.44 & 73.00 & 81.63
& 62.50 & 75.76 & 60.20 & 71.61 \\

QAFD-RAG
& 43.80 & 55.84 & 73.50 & \textbf{81.85}
& 61.20 & 74.75 & 59.50 & 70.81 \\

\rowcolor{methodblue}
Query-Aware Graph Retrieval (Ours)
& \textbf{45.90} & \textbf{57.72} & 73.20 & 81.32
& \textbf{63.20} & \textbf{76.46}
& \textbf{60.77} & \textbf{71.83} \\
\bottomrule
\end{tabular}%
}
\end{table*}

\subsection{Main Results}
\label{subsec:main_results}
The main experimental results are presented in~\Cref{tab:main_results}, and we have the following observations.

\textbf{\method{} consistently outperforms all single-turn and multi-turn baselines.}
The best \method{} variant achieves the highest average performance across the three benchmarks, surpassing the strongest baseline by 3.17 EM points and 2.97 F1 points.
The improvements are also consistent across three benchmarks, demonstrating the effectiveness of \method{} for multi-hop QA.

\textbf{Multi-turn interaction does not uniformly improve GraphRAG retrievers.}
Both multi-turn interaction frameworks improve HippoRAG~2 and MemGraphRAG on 2Wiki but degrade them on HotpotQA, while only IRCoT yields consistent average gains in both EM and F1.
The performance differences are therefore related to both the interaction framework and the question, which we further analyze from a retrieval perspective in~\S\ref{subsec:detailed-analysis}.

\textbf{\method{} remains robust under increasingly aggressive memory folding.}
The weak, medium, and heavy variants achieve comparable performance, 
even though heavy folding removes all raw passage text.
This suggests that the DEG preserves the evidence most relevant to subsequent reasoning, substantially reducing the need to retain previously retrieved passage text.

\subsection{Ablation Study}
We conduct ablation studies to examine the contributions of evidence memory and query-aware graph retrieval, with results reported in~\Cref{tab:ablation}.

\noindent \textbf{Evidence Memory.}
Removing memory folding yields comparable performance despite retaining all passages, indicating that \method{} can compress retrieval history with minimal loss.
Removing DEG-frontier reranking degrades average performance across all folding variants, showing the benefit of DEG-guided retrieval.
Removing DEG further reduces performance even with raw retrieval history retained, suggesting that DEG facilitates reasoning beyond context compression.

\noindent \textbf{Retrieval and Reasoning.}
We conduct retrieval-specific ablations in the single-turn setting to isolate the effects of retrieval mechanisms from query formulation and evolving evidence states in multi-turn reasoning.
Removing multi-turn reasoning causes the largest performance drop, particularly on MuSiQue and 2Wiki, while having little impact on HotpotQA. 
Notably, the single-turn variant still outperforms HippoRAG~2 and MemGraphRAG, while removing query-aware retrieval reduces it to HippoRAG~2 with a 1.39-point drop in average F1, demonstrating the benefit of our retrieval design.
We further ablate relation-aware fact weighting (rel. weight.) by replacing fact relevance with query--entity similarity, and synonym adaptation (syn. adapt.) by reverting synonym edges to static entity similarity as in HippoRAG~2.
Both ablations reduce average EM and F1, validating the two weighting mechanisms.

\begin{table*}[t]
\centering
\caption{Budget-controlled retrieval comparison
between single-turn and multi-turn retrieval.}
\label{tab:budget-controlled-retrieval}
\small
\setlength{\tabcolsep}{6pt}
\renewcommand{\arraystretch}{1.08}
\resizebox{\textwidth}{!}{%
\begin{tabular}{lcccccccccccc}
\toprule
\multirow{2}{*}{\textbf{Method}}
& \multicolumn{4}{c}{\textbf{MuSiQue}}
& \multicolumn{4}{c}{\textbf{2Wiki}}
& \multicolumn{4}{c}{\textbf{HotpotQA}} \\
\cmidrule(lr){2-5}
\cmidrule(lr){6-9}
\cmidrule(l){10-13}
& R@10 & CR@10 & R@15 & CR@15
& R@10 & CR@10 & R@15 & CR@15
& R@10 & CR@10 & R@15 & CR@15 \\
\midrule

Single-Turn
& 80.88 & 58.80 & 84.58 & 64.80
& 96.15 & 90.30 & 96.80 & 91.80
& \textbf{98.50} & \textbf{97.10}
& \textbf{98.85} & \textbf{97.80} \\

Multi-Turn
& \textbf{84.91} & \textbf{65.60}
& \textbf{86.48} & \textbf{68.90}
& \textbf{99.58} & \textbf{98.80}
& \textbf{99.62} & \textbf{98.90}
& 98.30 & 96.80 & 98.35 & 96.90 \\

\midrule
\textbf{Relative Gain (\%)}
& +4.98 & +11.56 & +2.25 & +6.33
& +3.57 & +9.41 & +2.91 & +7.73
& -0.20 & -0.31 & -0.51 & -0.92 \\
\bottomrule
\end{tabular}%
}
\end{table*}

\subsection{Detailed Analysis}
\label{subsec:detailed-analysis}

\textbf{Retrieval Backbone Generalization.}
We integrate HippoRAG~2, MemGraphRAG, and QAFD-RAG into \method{} by replacing only the retrieval backbone while retaining the reasoning workflow, DEG, frontier reranking, and heavy folding.
As shown in~\Cref{tab:backbone-generalization}, all three backbones improve substantially over their standalone single-turn counterparts, with HippoRAG~2 and MemGraphRAG also surpassing their IRCoT-based variants by 3.23 and 2.60 EM points, respectively.
These results demonstrate the generalizability of our multi-turn framework across retrieval backbones.

\begin{figure}[t]
    \centering
    \includegraphics[width=\linewidth]{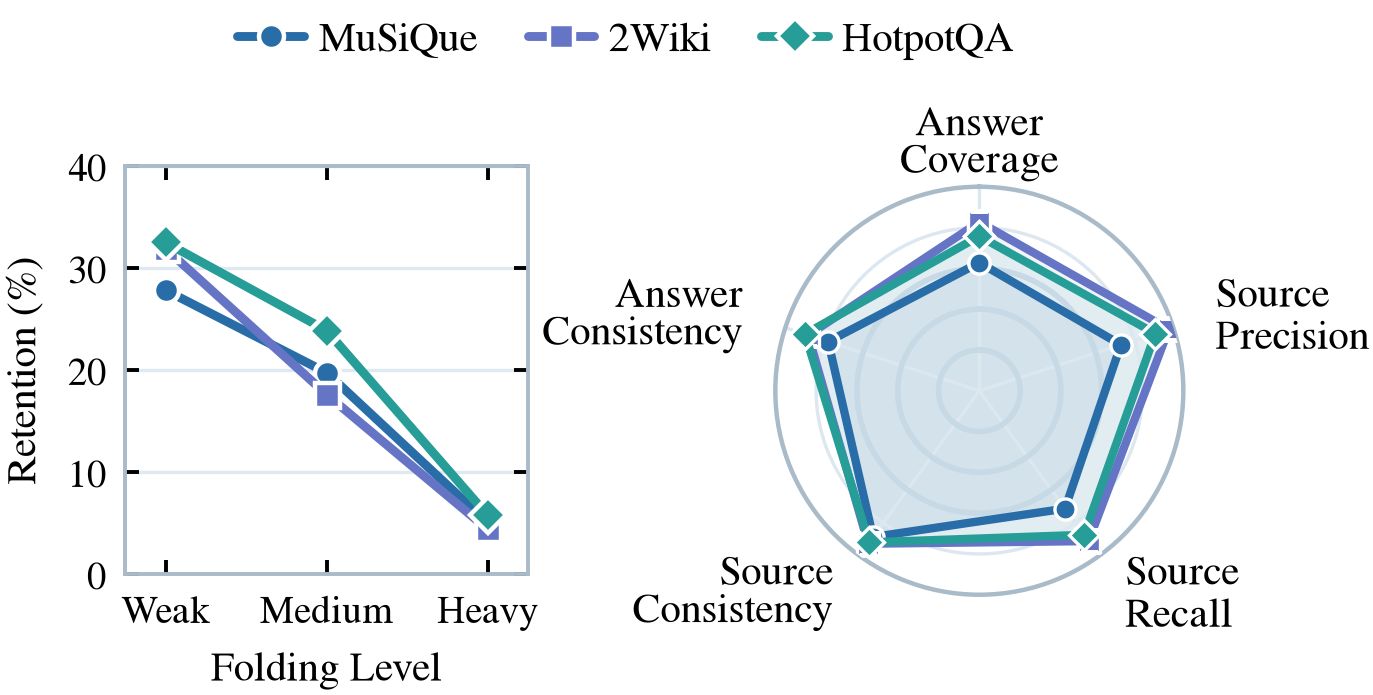}
    \caption{Folded-to-raw token ratios (left) and
    DEG quality (right) across datasets.}
    \label{fig:memory-deg-analysis}
\end{figure}

\noindent \textbf{Memory Folding Analysis.}
We measure the effect of memory folding using the token-length ratio between each folded historical observation and its raw counterpart. As shown in the left panel of~\Cref{fig:memory-deg-analysis}, this ratio decreases consistently from weak to medium and heavy folding across all three benchmarks, with heavy folding reducing historical observations to only about 5\% of their original length while preserving comparable QA performance.
This reduction also translates into substantial end-to-end inference token savings, reaching 37.95\% for four-turn interactions under heavy folding.
Detailed results across folding variants and reasoning turns are provided in Appendix~\ref{app:e2e-token-efficiency}.

\noindent \textbf{DEG Quality Analysis.}
We assess DEG accuracy through Answer Coverage and Source Precision/Recall against gold answers and supporting passages, and faithfulness through Source/Answer Consistency with cited passages and final predictions.
As shown in the right panel of~\Cref{fig:memory-deg-analysis}, both accuracy and faithfulness remain consistently strong across datasets, with 2Wiki showing the strongest overall quality and MuSiQue exhibiting relatively lower evidence coverage.

\begin{figure}[t]
    \centering
    \includegraphics[width=.9\linewidth]{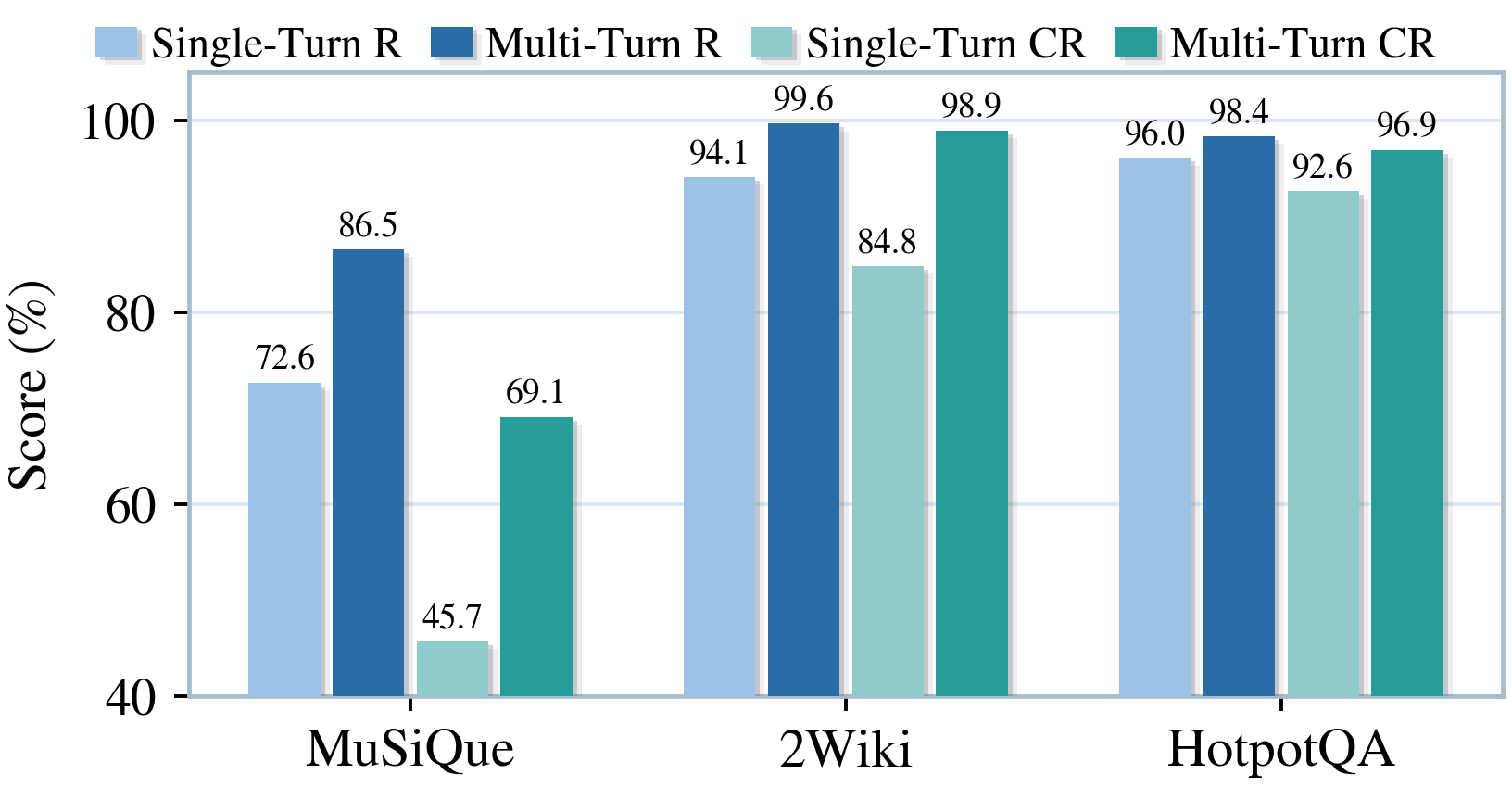}
    \caption{Retrieval performance across datasets.}
    \label{fig:multiturn-retrieval}
\end{figure}

\noindent \textbf{Multi-Turn Retrieval Analysis.}
As shown in~\Cref{fig:multiturn-retrieval}, multi-turn retrieval improves both Recall (R) and Complete Recall (CR) across datasets, with CR gains of 23.4\% and 14.1\% on MuSiQue and 2Wiki, respectively. By contrast, HotpotQA already achieves high initial coverage, and the redundant passages induced by multi-turn interaction may even hurt the QA performance.
To isolate these benefits from larger passage budgets, we compare single-turn and multi-turn retrieval using the same retriever under matched budgets.
As shown in~\Cref{tab:budget-controlled-retrieval}, multi-turn retrieval still improves R and CR on MuSiQue and 2Wiki despite often retrieving fewer passages, while yielding slightly lower recall on HotpotQA due to its already high initial coverage.
This trend aligns with the proportion of questions requiring at least three gold passages, which is $48.2\%$ for MuSiQue, $23.5\%$ for 2Wiki, and $0\%$ for HotpotQA, suggesting that iterative retrieval is particularly effective at recovering missing evidence rather than simply increasing the passage budget.
Further analysis by the number of gold supporting passages is provided in Appendix~\ref{app:retrieval-by-gold-passages}.

\section{Conclusions}
In this work, we introduced \method{}, a ``compass'' for multi-turn GraphRAG that tracks evidence and guides retrieval.
\method{} maintains a DEG as an explicit, source-aware working memory, while its query-aware relation graph conditions propagation on the evolving retrieval objective, allowing the retriever to prioritize edges that are relevant to the evidence currently being sought. 
Experiments on three multi-hop QA benchmarks demonstrate that \method{} consistently outperforms existing baselines while reducing reliance on raw retrieval history, providing an effective and traceable multi-turn GraphRAG solution.

\section*{Limitations}
Like existing GraphRAG methods, \method{} relies on the quality of the underlying graph for effective evidence acquisition. Although our experiments with different retrieval backbones employing distinct graph construction strategies demonstrate the generalizability of \method{}, retrieval performance may still be affected by the quality of extracted knowledge. In particular, using less capable LLMs for OpenIE may introduce incomplete or inaccurate facts into the graph, affecting subsequent graph-based retrieval.
Another limitation is that \method{} adopts a learning-free paradigm, leveraging the inherent reasoning capabilities of LLMs without additional policy training. While this design avoids the need for dedicated training, we have not explored how dynamic evidence memory and query-aware graph retrieval can benefit from explicit policy optimization. Integrating these mechanisms with reinforcement learning to jointly optimize evidence management, query formulation, and retrieval decisions represents a promising direction for future research.


\bibliography{custom}

\clearpage
\appendix

\twocolumn[{%
\setlength{\columnwidth}{\textwidth}
\setlength{\linewidth}{\textwidth}
\begin{algorithm}[H]
\caption{Multi-turn inference with \method{}}
\label{alg:compassrag}
\begin{algorithmic}[1]
    \Require question $Q$, corpus relation structure $\mathcal{R}$, and retrieval budget $T$
    \Ensure answer $\hat{y}$
    \State $\mathcal{M}_0 \gets \emptyset,\ q_0 \gets Q$\label{line:init-start} \Comment{DEG initialization}
    \State $\mathcal{O}_0 \gets \textsc{QueryAwareGraphRetrieval}(\mathcal{R},q_0,\mathcal{M}_0)$
    \State $\mathcal{H}_0 \gets [Q,\mathcal{O}_0,\mathcal{M}_0],\ t \gets 1$\label{line:init-end}
    \While{$t < T$}
        \State $(\Delta_t,a_t) \gets \textsc{Reasoner}(Q,\mathcal{H}_{t-1},\mathcal{M}_{t-1})$\label{line:reason-start}
        \State $\mathcal{M}_t \gets \textsc{UpdateDEG}(\mathcal{M}_{t-1},\Delta_t)$\label{line:update-end} \Comment{DEG update}
        \If{$\answertoken{} \in a_t$}\label{line:answer-start}
            \State $\hat{y} \gets \textsc{ParseAnswer}(a_t)$
            \State \Return $\hat{y}$\label{line:answer-end}
        \EndIf
        \If{$\searchtoken{} \in a_t$}\label{line:retrieval-start}
            \State $q_t \gets \textsc{ParseSearch}(a_t)$
            \State $\mathcal{O}_t \gets \textsc{QueryAwareGraphRetrieval}(\mathcal{R},q_t,\mathcal{M}_t)$\label{line:retrieval-end}
            \State $\mathcal{H}_t \gets \textsc{Fold}(\mathcal{H}_{t-1},\mathcal{O}_t,\Delta_t,\mathcal{M}_t)$\label{line:fold}
        \EndIf
        \State $t \gets t+1$
    \EndWhile
    \State $\hat{y} \gets \textsc{ForceAnswer}\!\left(Q,\mathcal{M}_{t-1},\bigcup_{i=0}^{t-1}\mathcal{O}_i\right)$\label{line:fallback}
    \State \Return $\hat{y}$
\end{algorithmic}
\end{algorithm}
}]

\section{Additional Method Details}
\label{app:method}

\subsection{Multi-Turn Inference Procedure}
\label{app:inference}

As summarized in Algorithm~\ref{alg:compassrag}, given a question $Q$, inference starts from an empty DEG with the original question $q_0=Q$. \method{} first performs query-aware graph retrieval over $\mathcal{R}$ to obtain the initial observation $\mathcal{O}_0$ and initializes the reasoning history $\mathcal{H}_0$ (Lines~\ref{line:init-start}--\ref{line:init-end}).
At each subsequent turn, a \textsc{Reasoner} LLM takes the question, current history, and accumulated DEG as input and produces a set of source-grounded evidence updates $\Delta_t$ together with an action $a_t$ (Line~\ref{line:reason-start}).
The evidence updates are first incorporated into $\mathcal{M}_t$ (Line~\ref{line:update-end}), explicitly recording newly established facts before the model decides whether to answer or retrieve additional evidence.
If $a_t$ contains an \answertoken{}, inference terminates, and the final answer is returned (Lines~\ref{line:answer-start}--\ref{line:answer-end}).
Otherwise, an \searchtoken{} specifies a focused query $q_t$ for the remaining information need.
Query-aware graph retrieval then uses $q_t$ and the current DEG $\mathcal{M}_t$ to retrieve the next observation $\mathcal{O}_t$ (Lines~\ref{line:retrieval-start}--\ref{line:retrieval-end}).
After retrieval, the reasoning history is folded according to the accumulated evidence to control context growth while preserving information useful for subsequent turns (Line~\ref{line:fold}).
The process alternates between explicit evidence accumulation and targeted evidence acquisition until an answer is produced or the retrieval budget is exhausted.
In the latter case, \textsc{ForceAnswer} generates the final output from the accumulated DEG and retrieved observations (Line~\ref{line:fallback}).

\subsection{Reasoner Prompt Template}
\label{app:prompt}

\Cref{tab:reasoner_prompt_template} presents the Reasoner prompt we used. Rather than directly generating an entire evidence graph, the Reasoner incrementally maintains the DEG through two operators. The two placeholders following Rule~2 correspond to the operator definitions in~\Cref{tab:evidence_update_operator_definitions} and the example in~\Cref{lst:evidence_update_operator_example}, respectively.

\begin{table*}[htbp]
\caption{Reasoner prompt template used by \method{}.}
\label{tab:reasoner_prompt_template}
\centering
\begin{tcolorbox}[
    colback=black!5,
    colframe=black!70!white,
    title=\textbf{Reasoner Prompt Template},
    fonttitle=\bfseries,
    arc=3mm,
    boxrule=0.5pt,
    left=2mm,
    right=2mm,
    top=1.5mm,
    bottom=1.5mm
]
\small
\begin{tabularx}{\linewidth}{@{}X@{}}
\textbf{system}\par
You are an evidence-driven reasoning agent solving multi-hop questions.\par\smallskip
You maintain a Dynamic Evidence Graph (DEG), a set of (subject, relation, object) triples grounded in retrieved documents. It starts empty and grows as you retrieve.\par\smallskip
\textbf{\#\# Input structure}\par
Each \textcolor{cyan!50!white}{\texttt{<observation>...</observation>}} block contains one or more retrieved documents. For every document you see:\par
\hspace*{1em}\texttt{[chunk-xxx]}\par
\hspace*{1em}\texttt{<full passage text>}\par\smallskip
\textbf{\#\# Loop each turn}\par
1. Check the question and current DEG, identifying what is known and what is missing.\par
2. If the latest \textcolor{cyan!50!white}{\texttt{<observation>...</observation>}} contains useful new facts for answering the question, record them into the DEG via \textcolor{blue!35!white}{\texttt{<update\_evidence>...</update\_evidence>}}.\par
3. Either issue a \textcolor{blue!50!white}{\texttt{<search>...</search>}} for the missing piece, or provide an \textcolor{teal!50!white}{\texttt{<answer>...</answer>}} if you already have enough evidence.\par\smallskip
\textbf{\#\# Response format} (always in this order, omitting a block only if it is marked optional)\par
\textcolor{black!70}{\texttt{<think>}} concise reasoning: what is known, what is missing, next step \textcolor{black!70}{\texttt{</think>}}\par
\textcolor{blue!35!white}{\texttt{<update\_evidence>}} optional JSON array, see below \textcolor{blue!35!white}{\texttt{</update\_evidence>}}\par
\textcolor{blue!50!white}{\texttt{<search>}} focused query for the missing information \textcolor{blue!50!white}{\texttt{</search>}}\par
(or, instead of search)\par
\textcolor{teal!50!white}{\texttt{<answer>}} direct final answer only, such as a name, date, number, or short phrase, with no explanation \textcolor{teal!50!white}{\texttt{</answer>}}\par\smallskip
\textbf{\#\# Rules}\par
1. \textcolor{black!70}{\texttt{<think>...</think>}} is always required. Exactly one of \textcolor{blue!50!white}{\texttt{<search>...</search>}} and \textcolor{teal!50!white}{\texttt{<answer>...</answer>}} must appear per response.\par
2. Use \textcolor{blue!35!white}{\texttt{<update\_evidence>...</update\_evidence>}} to record facts from the latest \textcolor{cyan!50!white}{\texttt{<observation>...</observation>}} into the DEG. Read the passage text yourself and extract only the (subject, relation, object) facts useful for answering the question; never fabricate them.\par
\texttt{\{Evidence Update Operator Definitions\}}\par
\texttt{\{Evidence Update Operator Example\}}\par\medskip

\textbf{user}\par
Question: \texttt{\{question\}}\par
\textcolor{blue!35!white}{\texttt{<evidence\_graph>}}\par
Query: \texttt{\{question\}}\par
Evidence Triples (0): \texttt{[]}\par
\textcolor{blue!35!white}{\texttt{</evidence\_graph>}}\par
\textcolor{cyan!50!white}{\texttt{<observation>}}\par
\texttt{\{initial retrieval results\}}\par
\textcolor{cyan!50!white}{\texttt{</observation>}}\par\medskip

\textbf{assistant}
\end{tabularx}
\end{tcolorbox}
\end{table*}

\begin{table*}[htbp]
\caption{Definitions of the evidence-update operators used by the Reasoner.}
\label{tab:evidence_update_operator_definitions}
\centering
\footnotesize
\begin{tabularx}{\textwidth}{@{}lX@{}}
\toprule
\textbf{Operator} & \textbf{Format and Description} \\
\midrule
\texttt{ADD\_TRIPLE} & \texttt{\{"op": "ADD\_TRIPLE", "subject": "...", "relation": "...", "object": "...", "doc\_id": "chunk-xxx"\}}\newline
\texttt{doc\_id} is the exact chunk ID shown in brackets in the observation. \\
\addlinespace[0.6em]
\texttt{MERGE\_ENTITIES} & \texttt{\{"op": "MERGE\_ENTITIES", "primary": "...", "secondary": "..."\}}\newline
\texttt{primary} is the name to keep, and \texttt{secondary} is the name to remove. The secondary entity must already be in the DEG and is matched case-insensitively. All of its edges are moved to the primary entity. \\
\bottomrule
\end{tabularx}
\end{table*}

\begin{lstlisting}[
    float=htbp,
    caption={Example of the evidence-update operators in the Reasoner prompt.},
    label={lst:evidence_update_operator_example},
    captionpos=t,
    basicstyle=\ttfamily\small,
    columns=fullflexible,
    keepspaces=true,
    showstringspaces=false,
    breaklines=true,
    frame=single,
    framerule=0.4pt,
    rulecolor=\color{black!40}
]
[
  {
    "op": "ADD_TRIPLE",
    "subject": "Marie Curie",
    "relation": "was born in",
    "object": "Poland",
    "doc_id": "chunk-a3f8b2"
  },
  {
    "op": "MERGE_ENTITIES",
    "primary": "Marie Curie",
    "secondary": "M. Curie"
  }
]
\end{lstlisting}

\subsection{Theoretical Analysis of Query-Aware Graph Retrieval}
\label{app:query-aware-retrieval-analysis}

We analyze the two weighting mechanisms that make graph propagation query-aware. Relation-aware fact weighting determines which extracted facts should carry relevance for the current query, while mean-adaptive synonym weighting calibrates propagation strengths of synonym edges to the relevance of their neighboring facts.

\subsubsection{Relation-Aware Fact Weighting}
\label{app:fact-weight-analysis}
For analytical clarity, we focus on the transition distribution conditional on selecting a fact edge and temporarily omit synonym and entity--passage edges. This simplification is valid because the other edge types affect only the total transition mass assigned to fact edges, not their relative allocation among the fact edges incident to the same entity.

To isolate the information encoded by a fact-edge weight, consider a query-independent connectivity weight and a query-dependent endpoint weight:
\begin{equation}
\begin{split}
w^{\mathrm{conn}}(s,r,o)&=c_{s,o},\\
w_q^{\mathrm{ent}}(s,r,o)&=g_q(s,o),
\end{split}
\label{eq:alternative-fact-weights}
\end{equation}
where $c_{s,o}$ is independent of the query and $g_q$ depends only on the endpoint entities. These two forms represent connectivity-based propagation as in HippoRAG~2~\citep{Gutierrez2025from} and endpoint-based query weighting such as the query--entity alignment used by QAFD-RAG~\citep{Zhou2026query}, respectively. In contrast, \method{} conditions the edge weight on the complete fact through~\Cref{eq:fact-weight}.

Both alternatives in~\Cref{eq:alternative-fact-weights} are invariant to the relation when the endpoints are fixed:
\begin{equation}
\begin{split}
w^{\mathrm{conn}}(s,r_1,o)&=w^{\mathrm{conn}}(s,r_2,o),\\
w_q^{\mathrm{ent}}(s,r_1,o)&=w_q^{\mathrm{ent}}(s,r_2,o).
\end{split}
\label{eq:relation-invariance}
\end{equation}
They therefore cannot change their propagation preference when two facts differ only in relation semantics. 
Complete-fact weighting is not subject to this invariance, as $(s,r_1,o)$ and $(s,r_2,o)$ will receive different scores according to their semantic similarity with $q$. 
It can similarly distinguish outgoing edges whose endpoint entities are comparably relevant to the query but whose relations are not.

This additional selectivity can be quantified locally. Let $\mathcal{E}^{\mathrm{fact}}(u)$ contain the $d$ fact edges incident to an entity $u$, and define its conditional fact-edge transition distribution as
\begin{equation}
    \overline{P}_q(f\mid u)=
    \frac{w_q^{\mathrm{fact}}(f)}
    {\sum_{e\in\mathcal{E}^{\mathrm{fact}}(u)}w_q^{\mathrm{fact}}(e)}.
    \label{eq:fact-conditional-transition}
\end{equation}
Suppose a query-relevant edge $f^+$ has weight at least $a>0$, while every competing edge has weight at most $b<a$. Then
\begin{equation}
    \overline{P}_q(f^+\mid u)
    \geq \frac{a}{a+(d-1)b}
    > \frac{1}{d}.
    \label{eq:relation-routing-bound}
\end{equation}
Uniform connectivity assigns only $1/d$ of the fact-edge transition mass to each edge. Endpoint weighting can exceed this baseline when endpoint relevance separates the candidates, but it returns the same preference when their endpoint scores are equal, regardless of their relations. Complete-fact weighting can instead use a relevance margin in the relation text to reduce propagation through mismatched branches.

In our ablation study, complete-fact relevance is replaced by query--entity similarity while the remaining retrieval components are fixed. As shown in~\Cref{tab:ablation}, its lower average performance (\textit{w/o} rel. weight.) empirically supports the benefits of relation-aware fact weighting.
Moreover, our single-turn variant in~\Cref{tab:ablation} outperforms both HippoRAG~2 and QAFD-RAG in~\Cref{tab:main_results}, providing evidence for the benefit of complete-fact weighting relative to connectivity-based and endpoint-based propagation, respectively.

\subsubsection{Mean-Adaptive Synonym Weighting}
\label{app:mean-synonym-analysis}

The semantic similarity between two entities serves two distinct purposes in a relation graph: determining whether a synonym edge should exist and controlling how strongly relevance should propagate through that edge. We retain entity similarity for graph construction, but use the query-adaptive mean in~\Cref{eq:mean-synonym} as the propagation weight. This separates the semantic validity of a synonym connection from its relevance to the current query.

To examine the effect of this design, let $\mathcal{E}^{\mathrm{fact}}(u)$ and $\mathcal{E}^{\mathrm{syn}}(u)$ denote the fact and synonym edges incident to an entity $u$, with degrees $d_f(u)=|\mathcal{E}^{\mathrm{fact}}(u)|$ and $d_s(u)=|\mathcal{E}^{\mathrm{syn}}(u)|$, respectively. Its total fact-edge weight is
\begin{equation}
    A_q(u)=\sum_{e\in\mathcal{E}^{\mathrm{fact}}(u)}
    w_q^{\mathrm{fact}}(e)=d_f(u)\mu_q(u).
    \label{eq:appendix-fact-mass}
\end{equation}

Suppose that each synonym edge $(u,v)$ instead retains the static endpoint similarity $\operatorname{sim}(u,v)$. Among the fact and synonym edges incident to $u$, the conditional share of outgoing weight assigned to synonym edges is
\begin{equation}
\small
\pi_q^{\mathrm{sim}}(u)=
\frac{\sum_{(u,v)\in\mathcal{E}^{\mathrm{syn}}(u)}\operatorname{sim}(u,v)}
{d_f(u)\mu_q(u)+
\sum_{(u,v)\in\mathcal{E}^{\mathrm{syn}}(u)}\operatorname{sim}(u,v)}.
\label{eq:static-synonym-share}
\end{equation}
By construction, a synonym edge is retained only when $\operatorname{sim}(u,v)\geq\delta_{\mathrm{syn}}$, where $\delta_{\mathrm{syn}}=0.8$ in our experiments. Its conditional share therefore satisfies
\begin{equation}
    \pi_q^{\mathrm{sim}}(u)\geq
    \frac{\delta_{\mathrm{syn}}d_s(u)}
    {d_f(u)\mu_q(u)+\delta_{\mathrm{syn}}d_s(u)}.
    \label{eq:static-synonym-share-bound}
\end{equation}
Consequently, static synonym weights are all at least $\delta_{\mathrm{syn}}$, whereas query--fact similarities rarely reach this level. This scale mismatch causes synonym edges to receive disproportionate transition mass, so relevance tends to circulate through synonym connections instead of propagating along evidence-bearing fact edges.

Mean-adaptive weighting removes this fixed high-weight baseline by deriving synonym weights from their neighboring query--fact similarities. The corresponding share is
\begin{equation}
    \pi_q^{\mathrm{mean}}(u)=\frac{N_q(u)}{2d_f(u)\mu_q(u)+N_q(u)}, 
    \label{eq:mean-synonym-share}
\end{equation}
where
\begin{equation}
    N_q(u)=d_s(u)\mu_q(u)+\sum_{(u,v)\in\mathcal{E}^{\mathrm{syn}}(u)}\mu_q(v).
\end{equation}
For two synonym edges $(u,v_1)$ and $(u,v_2)$ incident to the same entity $u$, their contributions to the transition mass of $u$ satisfy
\begin{equation}
\small
\frac{\tau_q((u,v_1)\mid u)}{\tau_q((u,v_2)\mid u)}
=\frac{w_q^{\mathrm{syn}}(u,v_1)}{w_q^{\mathrm{syn}}(u,v_2)}
=\frac{\mu_q(u)+\mu_q(v_1)}
{\mu_q(u)+\mu_q(v_2)},
\label{eq:mean-synonym-routing}
\end{equation}
where $\tau_q(e\mid u)$ denotes the transition mass contributed by edge $e$ at $u$. Consequently, if $\mu_q(v_1)>\mu_q(v_2)$, then more transition mass is routed from $u$ along the edge to $v_1$. Since a larger $\mu_q(v)$ indicates that the facts incident to $v$ are more relevant to $q$ on average, mean adaptation creates a relevance-guided local routing effect toward synonym neighbors connected to more relevant evidence. Static similarity may distinguish neighbors by semantic proximity, but it cannot adjust this preference according to their relevance to the current query. Moreover,
\begin{equation}
\small
\min\{\mu_q(u),\mu_q(v)\}
\leq w_q^{\mathrm{syn}}(u,v)
\leq \max\{\mu_q(u),\mu_q(v)\},
\label{eq:mean-synonym-bound}
\end{equation}
which keeps each synonym edge on the relevance scale of its endpoints. An edge is suppressed when both neighborhoods are irrelevant. If only one endpoint has relevant incident facts, the edge remains active with a reduced weight, allowing limited propagation to the other endpoint. Thus, mean adaptation provides query-aware scale calibration without discarding the semantic connectivity established during graph construction. The consistent improvements over static similarity in~\Cref{tab:ablation} (\textit{w/o} syn. adapt.) further validate the effectiveness of this query-adaptive weighting strategy.

\section{Implementation Details}
\label{app:implementation details}
\subsection{Datasets}
\label{app:datasets}
We evaluate all methods on the following three multi-hop QA datasets:
\begin{itemize}[leftmargin=*]
    \item \textbf{MuSiQue}~\citep{Trivedi2022musique} is constructed by composing connected single-hop questions in a bottom-up manner, containing questions requiring two to four reasoning hops.

    \item \textbf{2WikiMultiHopQA}~\citep{Ho2020constructing} combines Wikipedia text with Wikidata relations and uses logical rules and question templates to ensure that answering requires multiple reasoning steps.

    \item \textbf{HotpotQA}~\citep{Yang2018hotpotqa} is a Wikipedia-based benchmark whose questions require locating and combining evidence from multiple documents, including bridge and comparison questions. 
\end{itemize}

The statistics of the evaluation datasets are shown in~\Cref{tab:dataset_statistics}.
  \begin{table*}[t]
    \caption{Statistics of the evaluation datasets.}
    \label{tab:dataset_statistics}
    \centering
    \begin{tabular}{lccc}
        \toprule
        Dataset & \# Questions & \# Passages & Avg. \# Gold Passages \\
        \midrule
        MuSiQue & 1,000 & 11,656 & 2.65 \\
        2WikiMultiHopQA & 1,000 & 6,119 & 2.47 \\
        HotpotQA & 1,000 & 9,811 & 2.00 \\
        \bottomrule
    \end{tabular}
\end{table*}

\subsection{Evaluation Metrics}
\label{app:evaluation-metrics}

\paragraph{QA Performance.}
We use the standard normalized Exact Match (EM) and token-level F1 metrics. EM tests exact equality after normalization, while F1 is the harmonic mean of token precision and recall. 

\paragraph{DEG Quality.}
We evaluate the final DEG along accuracy and faithfulness dimensions. All metrics are reported as percentages, and we exclude yes/no questions from the two answer-based metrics because a relational DEG may support a binary conclusion without representing ``yes'' or ``no'' as an entity.

For accuracy, given an evaluation set $\mathcal{Q}$, Answer Coverage (ACov) is defined as
\begin{equation}
\small
\operatorname{ACov}
=\frac{1}{|\mathcal{Q}|}
\sum_{q\in\mathcal{Q}}
\mathbf{1}\!\left[
    \exists a\in\mathcal{A}_q,\,v\in\mathcal{V}^{\mathrm{ent}}_q:
    m_A(a,v)=1
\right],
\label{eq:metric-answer-coverage}
\end{equation}
where $\mathcal{A}_q$ is the set of gold answer aliases, and $\mathcal{V}^{\mathrm{ent}}_q$ is the entity set in the final DEG. The matching function $m_A(x,z)$ returns one when the normalized token sequence of $x$ occurs contiguously in $z$.

Source Precision (SP) measures how many passages cited by the final DEG are gold supporting passages:
\begin{equation}
    \operatorname{SP}
    =\frac{1}{|\mathcal{Q}|}
    \sum_{q\in\mathcal{Q}}
    \frac{|\mathcal{C}_q\cap\mathcal{D}^{\mathrm{gold}}_q|}{|\mathcal{C}_q|},
    \label{eq:metric-source-precision}
\end{equation}
where $\mathcal{C}_q$ denotes the unique source passages cited by relation edges in the final DEG, and $\mathcal{D}^{\mathrm{gold}}_q$ denotes the gold supporting passages. Conversely, Source Recall (SR) measures how completely the DEG covers the gold sources:
\begin{equation}
    \operatorname{SR}
    =\frac{1}{|\mathcal{Q}|}
    \sum_{q\in\mathcal{Q}}
    \frac{|\mathcal{C}_q\cap\mathcal{D}^{\mathrm{gold}}_q|}{|\mathcal{D}^{\mathrm{gold}}_q|}.
    \label{eq:metric-source-recall}
\end{equation}

For faithfulness, Source Consistency (SC) measures whether each DEG entity can be found in a source attached to one of its incident relation edges:
\begin{equation}
\small
\begin{split}
\operatorname{SC}
&=\frac{1}{|\mathcal{Q}|}\sum_{q\in\mathcal{Q}}\frac{1}{|\mathcal{V}^{\mathrm{ent}}_q|}\\
&\quad\sum_{v\in\mathcal{V}^{\mathrm{ent}}_q}\mathbf{1}\!\left[\exists d\in\mathcal{D}_q(v):m_S(v,d)=1\right],
\end{split}
\label{eq:metric-source-consistency}
\end{equation}
where $\mathcal{D}_q(v)$ contains the source passages associated with the relation edges incident to $v$, and $m_S$ is the normalized contiguous-token matching function used for entity--source matching. Finally, Answer Consistency (ACons) measures whether the predicted answer is represented by a DEG entity:
\begin{equation}
\small
\operatorname{ACons}
=\frac{1}{|\mathcal{Q}|}
\sum_{q\in\mathcal{Q}}
\mathbf{1}\!\left[\exists v\in\mathcal{V}^{\mathrm{ent}}_q: m_A(\hat{y}_q,v)=1\right],
\label{eq:metric-answer-consistency}
\end{equation}
where $\hat{y}_q$ is the predicted answer. Both $m_A$ and $m_S$ require a contiguous whole-token match.

\paragraph{Retrieval Performance.}
We evaluate retrieval quality using Recall and Complete Recall.
For each question $q$, let $\mathcal{D}_q^{\mathrm{retr}}$ denote the set of unique passages retrieved across all retrieval rounds and $\mathcal{D}^{\mathrm{gold}}_q$ the gold supporting passages.
Recall (R) measures the fraction of gold supporting passages successfully retrieved:
\begin{equation}
    \operatorname{R}
    =\frac{1}{|\mathcal{Q}|}
    \sum_{q\in\mathcal{Q}}
    \frac{|\mathcal{D}_q^{\mathrm{retr}}\cap\mathcal{D}^{\mathrm{gold}}_q|}{|\mathcal{D}^{\mathrm{gold}}_q|},
    \label{eq:metric-retrieval-recall}
\end{equation}
while Complete Recall (CR) measures the fraction of questions for which all gold supporting passages are retrieved:
\begin{equation}
    \operatorname{CR}
    =\frac{1}{|\mathcal{Q}|}
    \sum_{q\in\mathcal{Q}}
    \mathbf{1}\!\left[
        \mathcal{D}^{\mathrm{gold}}_q\subseteq\mathcal{D}_q^{\mathrm{retr}}
    \right].
    \label{eq:metric-retrieval-complete-recall}
\end{equation}

\subsection{Baselines}
\label{app:baselines}

We compare \method{} with the following single-turn and multi-turn baselines.

\paragraph{Single-Turn Methods.}
The single-turn baselines include conventional non-graph methods as well as representative GraphRAG approaches, all of which answer the question without iterative reasoner-driven query reformulation.
\begin{itemize}[leftmargin=*]
\item \textbf{Direct Inference} directly prompts the LLM to answer the question without retrieving any external evidence.

\item \textbf{Vanilla RAG}~\citep{Lewis2020retrieval} follows the standard RAG pipeline by retrieving passages with dense semantic similarity and providing the retrieved passages to the LLM for answer generation.

\item \textbf{RAPTOR}~\citep{Sarthi2024raptor} recursively embeds, clusters, and summarizes text chunks to construct a tree with progressively coarser levels of abstraction. At inference time, it retrieves relevant nodes from this hierarchy, including original chunks and higher-level summaries.

\item \textbf{MS-GraphRAG}~\citep{Edge2024local} uses an LLM to construct an entity--relation graph, detects hierarchical communities, and generates a summary report for each community. Its global-search pipeline generates partial responses from relevant community reports and aggregates them into the final response.

\item \textbf{HippoRAG}~\citep{Gutierrez2024hipporag} constructs a schemaless knowledge graph from OpenIE triples and connects semantically similar phrase nodes with synonym edges. Query named entities are linked to graph nodes to initialize Personalized PageRank (PPR), whose propagated node scores are aggregated over their supporting passages for retrieval.

\item \textbf{HippoRAG~2}~\citep{Gutierrez2025from} extends HippoRAG by introducing passage nodes and linking them to phrase nodes extracted from each passage. It filters query-relevant triples through LLM-based recognition memory and initializes PPR with both fact-induced phrase seeds and dense passage seeds before ranking passage nodes.

\item \textbf{LinearRAG}~\citep{Zhuang2026linearrag} avoids explicit relation extraction and constructs a relation-free Tri-Graph over entities, sentences, and passages using lightweight entity extraction and semantic linking. Retrieval first activates relevant entities through local semantic bridging and then applies PPR over the entity--passage graph for global importance aggregation and passage ranking.

\item \textbf{QAFD-RAG}~\citep{Zhou2026query} performs query-aware graph retrieval through flow diffusion over a knowledge graph. It constructs a passage--entity graph and dynamically reweights graph edges according to the semantic alignment between the query and endpoint nodes. It then propagates flow from query-relevant seeds through the reweighted graph and ranks passages according to the accumulated flow scores.

\item \textbf{MemGraphRAG}~\citep{Wu2026memgraphrag} organizes corpus knowledge into a three-layer memory of schemas, facts, and source passages, with a multi-agent indexing process for knowledge extraction and conflict resolution. At retrieval time, it retrieves candidates across the memory layers, projects them onto a hierarchical graph for query-aware node initialization, and applies PPR to rank relevant passages.

\end{itemize}

\paragraph{Multi-Turn Methods.}
These baselines interleave reasoning, retrieval, and answer generation, including RL-trained search policies and learning-free reasoning workflows instantiated with GraphRAG retrievers.
\begin{itemize}[leftmargin=*]
\item \textbf{R1-Searcher}~\citep{Song2025r1} trains a policy LLM to autonomously invoke external retrieval during multi-step reasoning through a two-stage outcome-based RL procedure.

\item \textbf{Search-R1}~\citep{Jin2025search} trains a policy LLM over multi-turn rollouts that interleave reasoning, search actions, retrieved information, and final-answer generation, using outcome-based RL with retrieved-token masking.

\item \textbf{GraphRAG-R1}~\citep{Yu2026graphrag} trains a policy LLM to perform multi-turn graph retrieval and reasoning through process-constrained RL, using process-level rewards to encourage effective retrieval.

\item \textbf{IRCoT with GraphRAG Retrievers}~\citep{Trivedi2023interleaving,Gutierrez2025from,Wu2026memgraphrag} instantiates the learning-free IRCoT workflow with either HippoRAG~2 or MemGraphRAG as the retrieval backend. Starting from the original question, the reasoner alternates between generating an intermediate reasoning step and using the newly generated step to guide the next graph retrieval.

\item \textbf{Search-R1-style with GraphRAG Retrievers}~\citep{Jin2025search,Gutierrez2025from,Wu2026memgraphrag} adopts the multi-turn interaction framework of Search-R1 with either HippoRAG~2 or MemGraphRAG as the retrieval backend. To ensure a fair comparison, these variants use only the Search-R1 interaction workflow rather than its learned RL policy, with Llama-3.3-70B-Instruct~\citep{Grattafiori2024llama} serving as the reasoner throughout the interaction.

\end{itemize}

\subsection{Hyperparameter Settings}
Following HippoRAG~2, we set the PPR damping factor $\gamma$ to $0.5$, the passage-seed weight $\eta$ to $0.05$, the synonym threshold $\delta_{\mathrm{syn}}$ to $0.8$ and the decoding temperature to $0$.
For DEG-frontier reranking, when the DEG is non-empty, we over-retrieve 10 additional passages to form a 15-candidate pool and set the reranking coefficient $\lambda=2.0$, selected using 1,000 examples from the MuSiQue training set.
All multi-turn methods use at most five interaction rounds and return five passages for each retrieval request.

\section{Additional Experiments}
\label{app:additional-experiments}
\begin{table}[t]
    \centering
    \caption{End-to-end inference
    token savings (\%) by reasoning turns.}
    \label{tab:e2e-token-efficiency}
    \renewcommand{\arraystretch}{1.08}
    \begin{tabular}{cccc}
        \toprule
        \textbf{\# Turns}
        & \textbf{Weak}
        & \textbf{Medium}
        & \textbf{Heavy} \\
        \midrule
        1 & 0.00 & 0.00 & 0.00 \\
        2 & 13.23 & 15.95 & 18.97 \\
        3 & 21.72 & 24.84 & 30.43 \\
        4 & \textbf{31.16} & \textbf{34.10} & \textbf{37.95} \\
        \bottomrule
    \end{tabular}
\end{table}

\subsection{End-to-End Token Efficiency of Memory Folding}
\label{app:e2e-token-efficiency}

To further quantify the efficiency benefits of memory folding, we evaluate end-to-end inference token savings across different folding variants and reasoning lengths. Specifically, we group questions by the number of reasoning turns and measure the reduction in total inference tokens, including both input and output tokens across all reasoning turns, relative to retaining the full retrieval history.

As shown in~\Cref{tab:e2e-token-efficiency}, token savings consistently increase with both folding aggressiveness and interaction length. For single-turn questions, no savings are observed because there are no historical observations to fold. As more observations accumulate over subsequent turns, memory folding provides increasingly substantial savings. For three-turn interactions, weak, medium, and heavy folding reduce total token consumption by $21.72\%$, $24.84\%$, and $30.43\%$, respectively, with further reductions of $31.16\%$, $34.10\%$, and $37.95\%$ for four-turn interactions. Together with the comparable QA performance across folding variants in~\Cref{tab:main_results}, these results demonstrate that memory folding effectively translates historical context compression into practical inference token savings, particularly in longer multi-turn interactions.

\begin{figure*}[t]
    \centering
    \includegraphics[width=\textwidth]{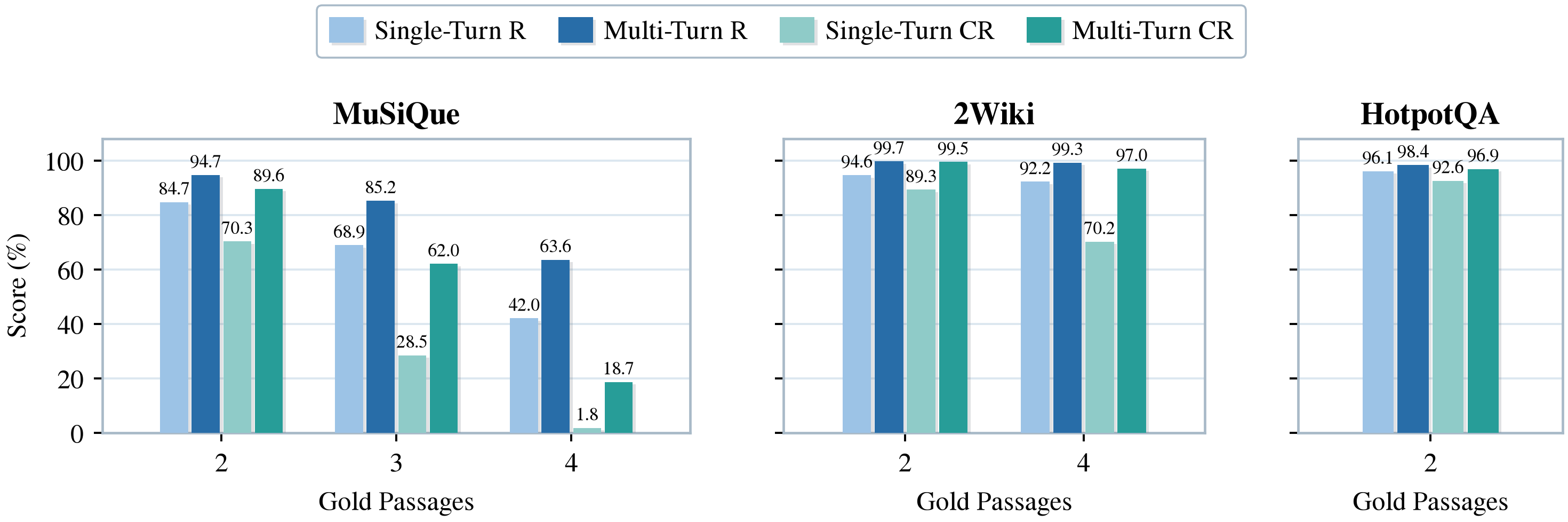}
    \caption{Single-turn and multi-turn retrieval performance across benchmarks,  grouped by the number of gold supporting passages.}
    \label{fig:multiturn-retrieval-by-sources}
\end{figure*}

\subsection{Retrieval Efficiency Analysis}
To quantify the computational overhead of query-aware graph retrieval, we compare our retriever with HippoRAG~2, which shares a similar graph construction and PPR-based retrieval pipeline. Unlike HippoRAG~2, which uses static graph edge weights, our retriever dynamically assigns edge weights according to the current query before performing PPR. We report the mean latency per retrieval query, including the time spent on query-conditioned edge weighting (Weight), PPR propagation (PPR), and the complete online retrieval (Total), across all three benchmarks.

\begin{table}[t]
    \centering
    \caption{Mean retrieval latency (ms/query).}
    \label{tab:retrieval-efficiency}
    \setlength{\tabcolsep}{3pt}
    \renewcommand{\arraystretch}{1.08}
    \resizebox{\linewidth}{!}{%
    \begin{tabular}{@{}lccccc@{}}
        \toprule
        \multirow{2}{*}{\textbf{Dataset}}
        & \multicolumn{2}{c}{\textbf{HippoRAG~2}}
        & \multicolumn{3}{c}{\textbf{Query-Aware G. Ret.}} \\
        \cmidrule(lr){2-3}\cmidrule(l){4-6}
        & PPR & Total & Weight & PPR & Total \\
        \midrule
        MuSiQue & 306.2 & 505.0 & 61.7 & 284.1 & 503.6 \\
        2Wiki & 258.8 & 396.4 & 22.6 & 253.5 & 394.0 \\
        HotpotQA & 305.3 & 488.2 & 56.6 & 284.2 & 487.3 \\
        \bottomrule
    \end{tabular}%
    }
\end{table}

As shown in~\Cref{tab:retrieval-efficiency}, query-conditioned edge weighting introduces only 22.6 to 61.7 ms of computational overhead, as it reuses the query--fact and query--passage similarity scores already computed for retrieval without requiring additional embedding computations. Meanwhile, query-aware PPR consistently takes less time than its counterpart in HippoRAG~2 across all three datasets. Overall, the total retrieval latency remains comparable to that of HippoRAG~2, with a relative difference of at most approximately $0.6\%$. Combined with the improved QA performance of our single-turn variant in~\Cref{tab:ablation}, these results demonstrate that query-aware graph retrieval improves retrieval effectiveness without materially increasing online retrieval latency.

\begin{figure*}[t]
    \centering
    \includegraphics[width=\textwidth]{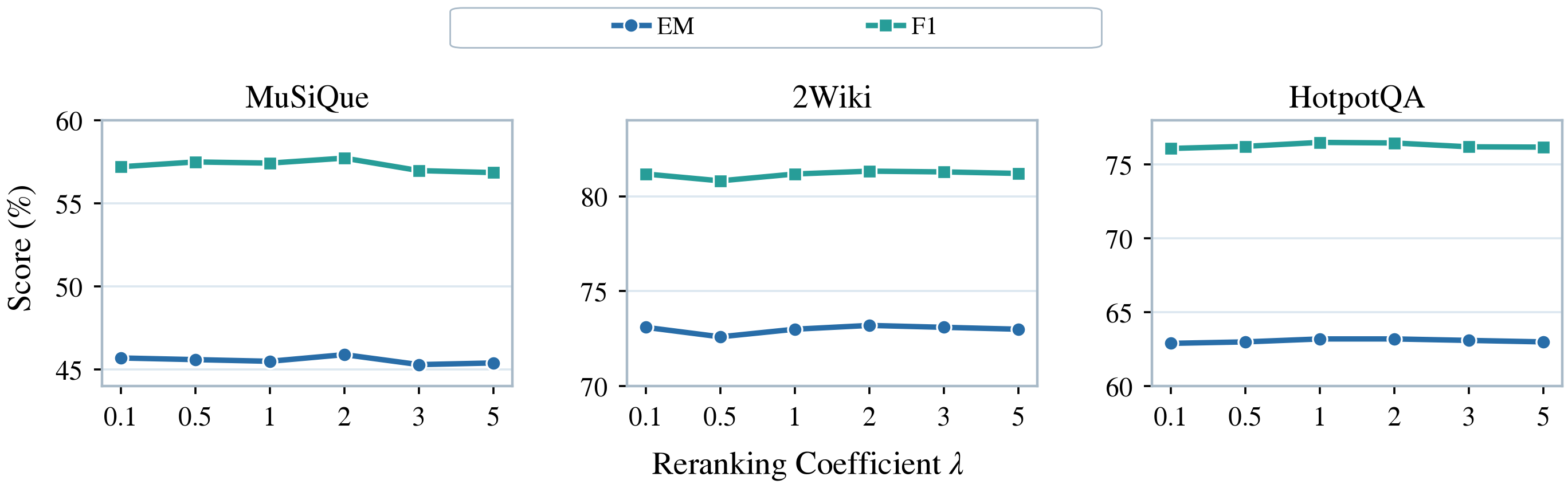}
    \caption{Sensitivity of QA performance to the DEG-frontier reranking coefficient $\lambda$.}
    \label{fig:reranking-sensitivity}
\end{figure*}

\begin{table*}[t]
\caption{Effect of initial retrieval on QA performance.}
\label{tab:initial-retrieval-performance}
\centering
\small
\setlength{\tabcolsep}{7pt}
\resizebox{\textwidth}{!}{
\begin{tabular}{llcccccccc}
\toprule
\multirow{2}{*}{\textbf{Folding}}
& \multirow{2}{*}{\shortstack{\textbf{Initial}\\\textbf{Retrieval}}}
& \multicolumn{2}{c}{\textbf{MuSiQue}}
& \multicolumn{2}{c}{\textbf{2Wiki}}
& \multicolumn{2}{c}{\textbf{HotpotQA}}
& \multicolumn{2}{c}{\textbf{Average}} \\
\cmidrule(lr){3-4}\cmidrule(lr){5-6}\cmidrule(lr){7-8}\cmidrule(l){9-10}
& & EM & F1 & EM & F1 & EM & F1 & EM & F1 \\
\midrule
\multirow{2}{*}{Weak}
& \cellcolor{methodblue}Yes & \cellcolor{methodblue}\textbf{46.30} & \cellcolor{methodblue}\textbf{57.45} & \cellcolor{methodblue}\textbf{72.90} & \cellcolor{methodblue}80.78 & \cellcolor{methodblue}62.60 & \cellcolor{methodblue}75.91 & \cellcolor{methodblue}\textbf{60.60} & \cellcolor{methodblue}71.38 \\
& No & 44.80 & 56.20 & 72.70 & \textbf{81.36} & \textbf{64.00} & \textbf{76.69} & 60.50 & \textbf{71.42} \\
\midrule
\multirow{2}{*}{Medium}
& \cellcolor{methodblue}Yes & \cellcolor{methodblue}\textbf{46.20} & \cellcolor{methodblue}\textbf{57.58} & \cellcolor{methodblue}\textbf{72.80} & \cellcolor{methodblue}80.54 & \cellcolor{methodblue}63.20 & \cellcolor{methodblue}76.56 & \cellcolor{methodblue}\textbf{60.73} & \cellcolor{methodblue}\textbf{71.56} \\
& No & 44.90 & 55.66 & 72.10 & \textbf{80.93} & \textbf{64.50} & \textbf{76.98} & 60.50 & 71.19 \\
\midrule
\multirow{2}{*}{Heavy}
& \cellcolor{methodblue}Yes & \cellcolor{methodblue}\textbf{45.90} & \cellcolor{methodblue}\textbf{57.72} & \cellcolor{methodblue}\textbf{73.20} & \cellcolor{methodblue}\textbf{81.32} & \cellcolor{methodblue}63.20 & \cellcolor{methodblue}\textbf{76.46} & \cellcolor{methodblue}\textbf{60.77} & \cellcolor{methodblue}\textbf{71.83} \\
& No & 45.20 & 56.22 & 71.90 & 80.70 & \textbf{63.40} & 76.14 & 60.17 & 71.02 \\
\bottomrule
\end{tabular}
}
\end{table*}
\begin{table*}[t]
\caption{Average number of Reasoner interaction turns per question.}
\label{tab:initial-retrieval-turns}
\centering
\setlength{\tabcolsep}{11pt}
\begin{tabular}{ccccccc}
\toprule
\multirow{2}{*}{\textbf{Folding}} & \textbf{Initial} & \multirow{2}{*}{\textbf{MuSiQue}} & \multirow{2}{*}{\textbf{2Wiki}} & \multirow{2}{*}{\textbf{HotpotQA}} & \multirow{2}{*}{\textbf{Average}} & \textbf{Turn} \\
& \textbf{Retrieval} & & & & & \textbf{Increase} \\
\midrule
\multirow{2}{*}{Weak}
& \cellcolor{methodblue}Yes & \cellcolor{methodblue}\textbf{2.33} & \cellcolor{methodblue}\textbf{1.53} & \cellcolor{methodblue}\textbf{1.40} & \cellcolor{methodblue}\textbf{1.75} & \cellcolor{methodblue}-- \\
& No & 3.54 & 2.77 & 2.53 & 2.95 & \textcolor{red!70!black}{$68.6\%\,\uparrow$} \\
\midrule
\multirow{2}{*}{Medium}
& \cellcolor{methodblue}Yes & \cellcolor{methodblue}\textbf{2.35} & \cellcolor{methodblue}\textbf{1.55} & \cellcolor{methodblue}\textbf{1.40} & \cellcolor{methodblue}\textbf{1.77} & \cellcolor{methodblue}-- \\
& No & 3.54 & 2.78 & 2.55 & 2.96 & \textcolor{red!70!black}{$67.2\%\,\uparrow$} \\
\midrule
\multirow{2}{*}{Heavy}
& \cellcolor{methodblue}Yes & \cellcolor{methodblue}\textbf{2.42} & \cellcolor{methodblue}\textbf{1.53} & \cellcolor{methodblue}\textbf{1.42} & \cellcolor{methodblue}\textbf{1.79} & \cellcolor{methodblue}-- \\
& No & 3.56 & 2.77 & 2.54 & 2.96 & \textcolor{red!70!black}{$65.4\%\,\uparrow$} \\
\bottomrule
\end{tabular}
\end{table*}

\subsection{Further Analysis of Multi-Turn Retrieval}
\label{app:retrieval-by-gold-passages}

Extending the analysis in~\Cref{fig:multiturn-retrieval}, we stratify each benchmark by the number of gold passages required by a question. Single-turn retrieval uses the initial observation, while multi-turn retrieval uses the deduplicated union of passages retrieved across all turns.

MuSiQue provides the clearest evidence-chain trend. As the chain length increases from two to four, single-turn R falls from $84.7\%$ to $42.0\%$, while single-turn CR falls more sharply from $70.3\%$ to $1.8\%$. Multi-turn retrieval consistently recovers part of this missing evidence, and its R improvement grows from $10.0\%$ to $21.6\%$.
A similar distinction appears in 2Wiki. Single-turn R is high for both the two- and four-passage groups, at $94.6\%$ and $92.2\%$, but single-turn CR decreases from $89.3\%$ to $70.2\%$. Thus, individual gold passages are often retrievable, while obtaining the complete four-passage set with one query is substantially harder. Multi-turn retrieval raises CR to $99.5\%$ and $97.0\%$ for the two groups, showing that focused follow-up queries are particularly effective at completing the larger evidence set. HotpotQA contains only two-passage questions and already obtains $96.1\%$ R and $92.6\%$ CR from the initial retrieval. With little missing gold evidence left to recover, subsequent turns mainly introduce non-gold passages, adding noise that can distract the Reasoner and hurt QA performance.
Overall, the stratified results show that multi-turn retrieval is most beneficial when answering requires a larger set of passages that a single query is unlikely to retrieve completely. When the original query already covers most of a small evidence set, as in HotpotQA, additional retrieval may introduce noise rather than useful evidence.

\subsection{Sensitivity to DEG-Frontier Reranking}
\label{app:reranking-sensitivity}
To examine the robustness of DEG-frontier reranking, we conduct a sensitivity analysis with respect to its coefficient $\lambda$, which controls the strength of the frontier-coverage boost in~\Cref{eq:deg-rerank}. A larger $\lambda$ places greater emphasis on uncited passages connected to the current evidence frontier, whereas a smaller $\lambda$ makes the ranking rely more heavily on the original PPR scores. We vary $\lambda$ from $0.1$ to $5.0$ while keeping all other experimental settings fixed.

As shown in~\Cref{fig:reranking-sensitivity}, QA performance remains stable across a wide range of $\lambda$ values, with variations of at most $0.6$ EM points and $0.9$ F1 points on each benchmark.
The selected value $\lambda=2.0$ achieves the highest EM and F1 on MuSiQue and 2Wiki, while maintaining near-optimal performance on HotpotQA.
These results indicate that DEG-frontier reranking is robust to its coefficient and does not rely on a narrowly tuned value.

\begin{table*}[!htbp]
\caption{Single-turn and multi-turn answers to the same question.}
\label{tab:case-study-summary}
\centering
\small
\setlength{\tabcolsep}{5pt}
\renewcommand{\arraystretch}{1.15}
\begin{tabularx}{\textwidth}{@{}lXl>{\raggedright\arraybackslash}p{0.3\textwidth}l@{}}
\toprule
\textbf{Dataset} & \textbf{Question} & \textbf{Gold} & \textbf{Single-turn} & \textbf{Multi-turn} \\
\midrule
MuSiQue
& How many episodes are in season 5 of the series with The Bag or the Bat?
& 12
& \textcolor{red!70!black}{The information is not available for ``Ray Donovan'' $\times$}
& \textcolor{teal!70!black}{12 $\checkmark$} \\
\bottomrule
\end{tabularx}
\end{table*}

\subsection{Effect of Initial Retrieval}
\label{app:initial-retrieval}
We examine whether retrieving with the original question before the first Reasoner call provides a useful initialization. In the variant without initial retrieval, the Reasoner must first formulate a search query without observing any external evidence. The total retrieval budget remains unchanged between the two settings.
As shown in~\Cref{tab:initial-retrieval-performance}, initial retrieval consistently benefits MuSiQue, whose longer compositional questions leave more room for the original question to provide a useful starting point. It also improves the average performance under medium and heavy folding, while the two weak-folding variants remain comparable on average. On HotpotQA, where retrieval with the original question already has high coverage, allowing the Reasoner to formulate the first query can occasionally yield slightly higher performance. 

The efficiency benefit is more consistent. As reported in~\Cref{tab:initial-retrieval-turns}, initial retrieval reduces the average number of Reasoner turns from approximately $3.0$ to $1.8$ across all folding levels. The final column reports the relative increase caused by removing this initialization, which ranges from $65.4\%$ to $68.6\%$. By supplying evidence before the first Reasoner call, initial retrieval removes the otherwise evidence-free query-formulation turn and allows the Reasoner to begin directly from retrieved information. It therefore reduces interaction cost while improving average QA performance in most settings.

\begin{table*}[th]
\centering
\footnotesize
\caption{Multi-turn interaction example of \method{}.}
\label{tab:case-study-musique}
\renewcommand{\arraystretch}{1.06}
\begin{tabularx}{\textwidth}{@{}X@{}}
\toprule
\textbf{Question.} How many episodes are in season 5 of the series with The Bag or the Bat? \\
\textbf{Gold answer.} 12. \\
\midrule

\textbf{[Initialization]}\\
\textcolor{cyan!50!white}{\texttt{<observation>}}\par
Retrieved Documents (5):\par
\texttt{[chunk-A]} \textbf{The Bag or the Bat.}
``The Bag or the Bat'' is the pilot episode of the Showtime original series ``Ray Donovan'', and premiered on June 30, 2013. The series premiere was directed by Allen Coulter and written by series creator Ann Biderman. Prior to the premiere television airing, the episode was uploaded to YouTube by Showtime and was previewed over 150,000 times.\par
\textit{[4 irrelevant passages omitted]}\par
\textcolor{cyan!50!white}{\texttt{</observation>}}\par
\textcolor{blue!35!white}{\texttt{<evidence\_graph>}}\par
Query: How many episodes are in season 5 of the series with The Bag or the Bat?\par
Evidence Triples (0): $[]$\par
\textcolor{blue!35!white}{\texttt{</evidence\_graph>}} \\
\midrule

\textbf{[Turn 1]}\\
\textcolor{gray}{\texttt{<think>} \textit{The question asks for the number of episodes in season 5 of the series with ``The Bag or the Bat''. From the observation, we can identify that ``The Bag or the Bat'' is the pilot episode of the series ``Ray Donovan''. However, the number of episodes in season 5 of ``Ray Donovan'' is not mentioned in the provided documents. We need to search for this information.} \texttt{</think>}}\par
\textcolor{blue!35!white}{\texttt{<update\_evidence>}}\par
\texttt{[}\par
\texttt{\{"op": "ADD\_TRIPLE", "subject": "The Bag or the Bat", "relation": "is pilot episode of", "object": "Ray Donovan", "doc\_id": "chunk-A"\}}\par
\texttt{]}\par
\textcolor{blue!35!white}{\texttt{</update\_evidence>}}\par
\searchtoken{} Ray Donovan season 5 episode count \textcolor{blue!50!white}{\texttt{</search>}}\par
\textcolor{cyan!50!white}{\texttt{<observation>}}\par
Retrieved Documents (5):\par
\texttt{[chunk-B]} \textbf{List of Ray Donovan episodes.}
Season Episodes Originally aired First aired Last aired 12 June 30, 2013 (2013 - 06 - 30) September 22, 2013 (2013 - 09 - 22) 12 July 13, 2014 (2014 - 07 - 13) September 28, 2014 (2014 - 09 - 28) 12 July 12, 2015 (2015 - 07 - 12) September 27, 2015 (2015 - 09 - 27) 12 June 26, 2016 (2016 - 06 - 26) September 18, 2016 (2016 - 09 - 18) 5 12 August 6, 2017 (2017 - 08 - 06) October 29, 2017 (2017 - 10 - 29)\par
\texttt{[chunk-A]} \textbf{The Bag or the Bat.} \ldots\par
\textit{[3 irrelevant passages omitted]}\par
\textcolor{cyan!50!white}{\texttt{</observation>}}\par
\textcolor{blue!35!white}{\texttt{<evidence\_graph>}}\par
Query: How many episodes are in season 5 of the series with The Bag or the Bat?\par
Evidence Triples (1): [(The Bag or the Bat, is pilot episode of, Ray Donovan)]\par
\textcolor{blue!35!white}{\texttt{</evidence\_graph>}} \\
\midrule

\textbf{[Turn 2]}\\
\textcolor{gray}{\texttt{<think>} \textit{We have the evidence that ``The Bag or the Bat'' is the pilot episode of the series ``Ray Donovan''. From the provided documents, we can see that season 5 of ``Ray Donovan'' has 12 episodes, as listed in the table in chunk-B. We can now answer the question.} \texttt{</think>}}\par
\textcolor{blue!35!white}{\texttt{<update\_evidence>}}\par
\texttt{[}\par
\texttt{\{"op": "ADD\_TRIPLE", "subject": "Ray Donovan", "relation": "has number of episodes in season 5", "object": "12", "doc\_id": "chunk-B"\}}\par
\texttt{]}\par
\textcolor{blue!35!white}{\texttt{</update\_evidence>}}\par
\answertoken{} 12 \textcolor{teal!50!white}{\texttt{</answer>}}\par
\textcolor{blue!35!white}{\texttt{<evidence\_graph>}}\par
Query: How many episodes are in season 5 of the series with The Bag or the Bat?\par
Evidence Triples (2): [(The Bag or the Bat, is pilot episode of, Ray Donovan), (Ray Donovan, has number of episodes in season 5, 12)]\par
\textcolor{blue!35!white}{\texttt{</evidence\_graph>}} \\
\bottomrule
\end{tabularx}
\end{table*}

\subsection{Case Study}
\label{app:case-study}
We use one MuSiQue example to illustrate two aspects of \method{}. 
First, \Cref{tab:case-study-summary,tab:case-study-musique} compare the single-turn result with the multi-turn trajectory, showing how a focused follow-up query completes a missing reasoning step. 
Second, \Cref{tab:case-study-folding} compares how weak, medium, and heavy folding represent the initial retrieval after it has been processed in Turn~1. The trajectory displays the DEG after every turn for clarity, although the Reasoner receives only its latest state during actual inference. For readability, we abbreviate the two evidence-bearing passage identifiers as \texttt{chunk-A} and \texttt{chunk-B}.

\paragraph{Multi-Turn Evidence Acquisition.}
The initial retrieval identifies Ray Donovan as the bridge entity but does not provide its fifth-season episode count. As shown in \Cref{tab:case-study-musique}, the Reasoner records this relation in the DEG and converts the unresolved step into a focused query. The next observation supplies the missing value, allowing the Reasoner to extend the DEG and answer correctly. In contrast, the single-turn variant only observes the first half of the evidence chain among its top-ranked passages and reports that the requested information is unavailable.

\paragraph{Memory Folding.}
After Turn~1, the initial retrieval has been processed and becomes historical context. 
Across all three folding variants, the Reasoner adds the same bridge fact, (\texttt{The Bag or the Bat}, \texttt{is pilot episode of}, \texttt{Ray Donovan}), to the latest DEG and issues the same follow-up query.
Their only difference is how the processed initial observation is represented in the next turn. As shown in~\Cref{tab:case-study-folding}, weak folding removes the four uncited passages but retains the cited passage in full, medium folding keeps only its DEG-relevant sentence, and heavy folding replaces all passage text with a short retrieval trace. The evidence needed for subsequent reasoning remains available through the latest DEG in every variant.

\begin{table*}[t]
\centering
\footnotesize
\caption{The initial observation after Turn~1 under the three memory-folding levels.}
\label{tab:case-study-folding}
\setlength{\tabcolsep}{6pt}
\renewcommand{\arraystretch}{1.08}
\begin{tabular}{@{}>{\centering\arraybackslash}m{2cm}
                >{\raggedright\arraybackslash}m{\dimexpr\textwidth-2cm-2\tabcolsep\relax}@{}}
\toprule
\textbf{Folding Level} & \textbf{Folded Historical Observation} \\
\midrule
Weak
&
\textcolor{cyan!50!white}{\texttt{<observation>}}\par
Retrieved Documents (1):\par
\texttt{[chunk-A]}\par
\textbf{The Bag or the Bat.} ``The Bag or the Bat'' is the pilot episode of the Showtime original series ``Ray Donovan'', and premiered on June 30, 2013. The series premiere was directed by Allen Coulter and written by series creator Ann Biderman. Prior to the premiere television airing, the episode was uploaded to YouTube by Showtime and was previewed over 150,000 times.\par
\textcolor{cyan!50!white}{\texttt{</observation>}}
\\
\midrule
Medium
&
\textcolor{cyan!50!white}{\texttt{<observation>}}\par
Retrieved Documents (1):\par
\texttt{[chunk-A]}\par
\textbf{The Bag or the Bat.} ``The Bag or the Bat'' is the pilot episode of the Showtime original series ``Ray Donovan'', and premiered on June 30, 2013.\par
\textcolor{cyan!50!white}{\texttt{</observation>}}
\\
\midrule
Heavy
&
\textcolor{cyan!50!white}{\texttt{<observation>}}\par
[Searched ``How many episodes are in season 5 of the series with The Bag or the Bat?'' --- 1 relevant doc(s) found, evidence added to DEG]\par
\textcolor{cyan!50!white}{\texttt{</observation>}}
\\
\bottomrule
\end{tabular}
\end{table*}

\end{document}